\documentclass{article}

\usepackage[utf8]{inputenc}
\usepackage[T1]{fontenc}
\usepackage{microtype}
\usepackage{graphicx}
\usepackage{subcaption}
\usepackage{booktabs}
\usepackage{tabularx}
\usepackage{array}

\usepackage{hyperref}

\usepackage[preprint]{icml2027}

\usepackage{colortbl}
\definecolor{bandgray}{gray}{0.94}

\usepackage{amsmath}
\usepackage{amssymb}
\usepackage{mathtools}
\usepackage{amsthm}
\usepackage{cancel}

\usepackage[capitalize,noabbrev]{cleveref}

\hypersetup{
  pdftitle={A Unified Perspective on Cooperative Multi-Agent Reinforcement Learning},
  pdfauthor={Zhiyuan Li},
}

\theoremstyle{plain}
\newtheorem{theorem}{Theorem}[section]
\newtheorem{proposition}[theorem]{Proposition}
\newtheorem{lemma}[theorem]{Lemma}
\newtheorem{corollary}[theorem]{Corollary}
\theoremstyle{definition}

\theoremstyle{remark}
\newtheorem{remark}[theorem]{Remark}

\newcommand{\E}{\mathbb{E}}
\newcommand{\KL}{\mathrm{KL}}
\newcommand{\Var}{\mathrm{Var}}
\newcommand{\TC}{\mathrm{TC}}
\newcommand{\pa}{\mathrm{pa}}
\newcommand{\pre}{\mathrm{pre}}

\icmltitlerunning{A Unified Perspective on Cooperative Multi-Agent Reinforcement Learning}

\begin{document}

\twocolumn[
  \icmltitle{A Unified Perspective on Cooperative Multi-Agent Reinforcement Learning}

  \begin{icmlauthorlist}
    \icmlauthor{Zhiyuan Li}{aalto}
  \end{icmlauthorlist}

  \icmlaffiliation{aalto}{Department of Electrical Engineering and Automation, Aalto University, Finland}

  \icmlkeywords{Cooperative Multi-Agent Reinforcement Learning, Policy Projection, Alpha-Divergence, Decentralized Execution, Value Decomposition, Sequential Updates, Optimistic Learning}

  \vskip 0.3in
]

\printAffiliationsAndNotice{}

\begin{abstract}
Cooperative multi-agent reinforcement learning has produced a wide variety of objectives, value factorizations, and update schedules for coordinating decentralized agents. In this work, we show that a single policy-projection equation unifies many of these seemingly distinct methods. Specifically, each algorithm minimizes an expected $\alpha$-divergence between two conditional action distributions: a centralized target policy conditioned on global state information, and a restricted team policy conditioned on each agent's available information. Under this formulation, policy gradients, value decomposition, sequential updates, autoregressive policies, and optimistic learning all arise as closed-form instances of the same projection problem. Expressing these families in one equation separates their core design choices, such as divergence order, teammate reference, and conditioning structure, so techniques from one family transfer naturally to another. Beyond connecting over 25 representative methods, the closed-form solution clarifies when sequential updates outperform simultaneous ones and shows how coordination difficulty scales with team size. It also yields a simple two-stage projection that applies optimism to uncertain teammates while taking an ordinary expectation over environment randomness.
\end{abstract}

\section{Introduction}
\label{sec:intro}

\begin{figure*}[tp]
  \centering
  \includegraphics[width=0.88\textwidth]{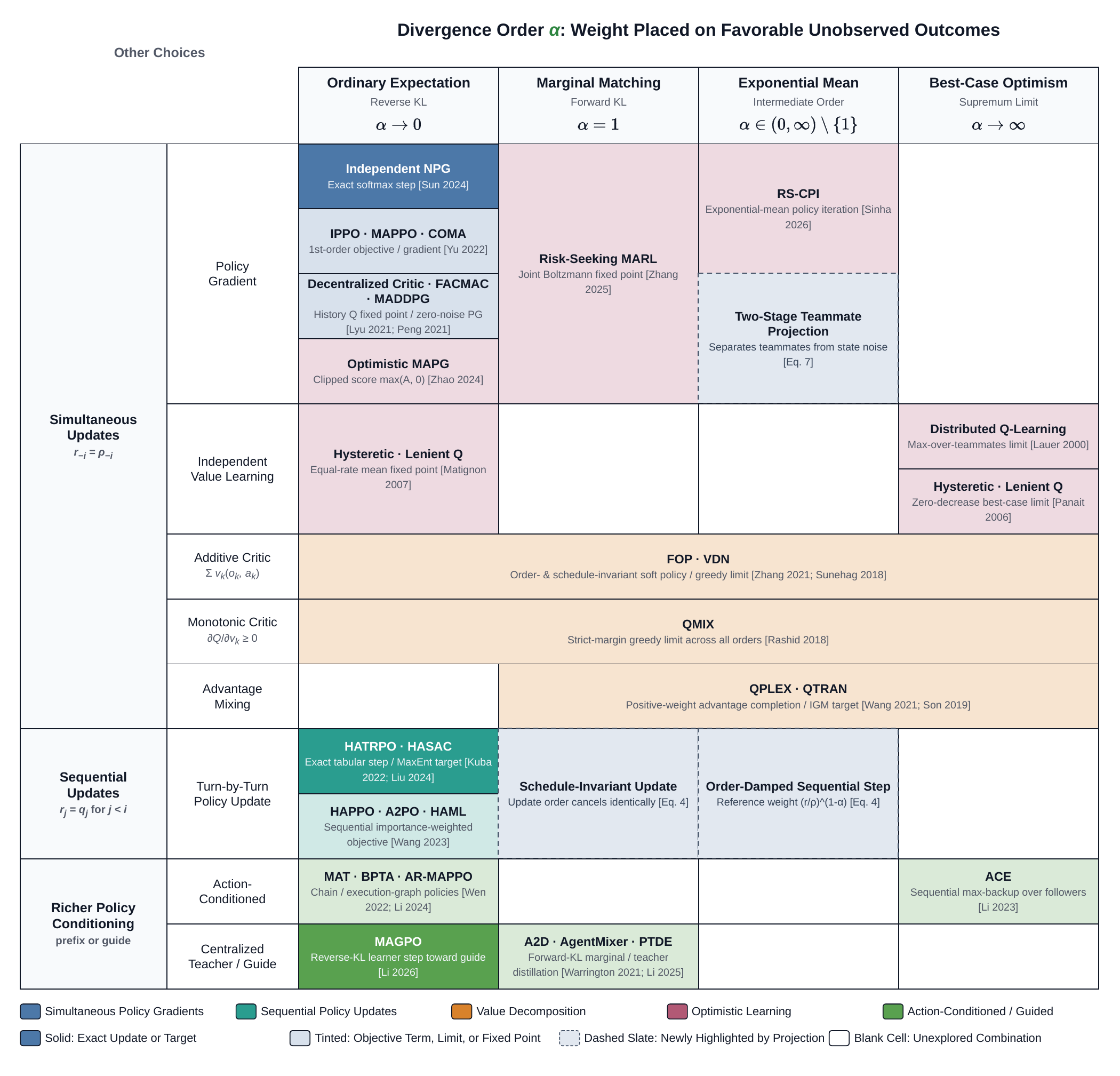}
  \caption{\textbf{A periodic table of cooperative multi-agent learning methods.} Varying how a centralized target distribution is constructed and projected onto individual agent policies recovers over 25 cooperative learning algorithms.}
  \label{fig:periodic}
\end{figure*}

In cooperative multi-agent reinforcement learning, multiple agents interact in a shared environment to maximize a common return. Learning coordinated behavior is governed by two structural constraints: the joint action space grows exponentially with team size, and partial observability or communication limits often restrict what each agent can observe at execution. Depending on what information is shared during training and execution, existing methods span three regimes: centralized execution such as autoregressive sequence policies, fully decentralized learning such as independent policy gradients and optimistic Q-learners, and centralized training with decentralized execution (CTDE) via value factorization, centralized critics, sequential agent updates, or teacher distillation. Across both value-based and policy-based designs, each family was developed to address specific obstacles, including credit assignment, non-stationarity, conflicting concurrent updates, and Pareto-suboptimal equilibria. Yet because these algorithms are formulated under separate regimes and parameterizations, it remains unclear how their updates relate or which design choices govern coordination in a given task.

In this work, we show that a single policy-projection formulation connects these approaches across centralized, CTDE, and decentralized regimes. The core idea is simple: if one learner controlled the entire team with full information, a regularized policy-improvement step would define a correlated joint target distribution over actions. Obtaining an executable update for each agent then reduces to minimizing an expected $\alpha$-divergence between this joint target and a team policy restricted to each agent's available information. Varying four choices in this projection, namely what each policy conditions on, which reference policies represent its teammates, the divergence order $\alpha$, and the target score, recovers both value-based and policy-based updates across the literature. In particular, changing $\alpha$ moves local updates continuously from ordinary expectation as $\alpha \to 0$ through marginal matching at $\alpha = 1$ to best-case optimism as $\alpha \to \infty$.

Previous work has typically unified methods within one family or connected two ideas at a time, such as grouping sequential updates under mirror learning \citep{haml}, linking sequential advantage decomposition to sequence models \citep{mat}, or combining entropy-regularized policies with value decomposition \citep{fop, omiga}. Here we place over 25 representative methods spanning policy gradients, value decomposition, sequential updates, autoregressive policies, teacher distillation, and optimistic learning within a single closed-form update, summarized in Figure~\ref{fig:periodic}. Viewing these methods in one equation makes it clear what assumptions each algorithm relies on, how their updates differ, and how ideas from one family can be transferred to another.

Beyond unifying existing algorithms, this closed-form view reveals new properties of multi-agent coordination and guides new update rules. Our main contributions are:
\begin{itemize}
  \item We formulate cooperative policy learning as minimizing an expected $\alpha$-divergence between a joint improvement step and restricted agent policies, and derive its closed-form local solution.
  \item We connect over 25 value-based and policy-based methods as specific choices within this single update, clarifying both exact equivalences and limiting approximations.
  \item We use the closed-form update to characterize when agent update order matters, combine optimism toward teammates with ordinary expectation over environment randomness, and show how required optimism scales linearly with team size.
\end{itemize}

\section{Related Work}
\label{sec:related}

Cooperative multi-agent reinforcement learning spans a wide range of methods across centralized, CTDE, and decentralized settings. Below we review the four main threads connected by our formulation; for comprehensive surveys, see \citet{survey}, \citet{zhang_survey21}, \citet{albrecht24}, and \citet{amato24}.

\paragraph{Value Decomposition and Centralized Critics.}
Most CTDE methods train simultaneous local policies from a centralized return estimate via two main routes. Value-decomposition methods such as VDN \citep{vdn}, QMIX \citep{qmix}, QTRAN \citep{qtran}, and QPLEX \citep{qplex} constrain how the joint action-value is built from per-agent utilities so that local greedy actions match the joint greedy action. Centralized-critic actor-critic methods, including MADDPG \citep{maddpg}, COMA \citep{coma}, MAPPO \citep{mappo}, and FACMAC \citep{facmac}, instead avoid monotonic constraints on the critic and update local actors by policy gradients, alongside fully local counterparts like IPPO \citep{ippo}. In our formulation, both routes correspond to simultaneous projections, differing in whether they constrain the target score and whether agents select greedy actions or take regularized policy steps.

\paragraph{Sequential Updates and Action-Conditioned Policies.}
When all agents update simultaneously, individually beneficial steps can conflict and reduce team return. Sequential policy-optimization methods prevent this by decomposing how joint actions improve over the current policy across an ordering of agents, updating policies one at a time against predecessors' updated policies while keeping execution local, as in HATRPO, HAPPO \citep{hatrpo}, HASAC \citep{hasac}, and A2PO \citep{a2po}. Building on the same sequential decomposition, autoregressive and graph-based methods instead condition each agent's action at execution on predecessors' chosen actions, as in MAT \citep{mat}, ACE \citep{ace}, and BPTA \citep{bpta}. In our formulation, these two approaches correspond directly to two distinct choices: holding earlier teammates at their newly updated policies during training, versus expanding what each agent's policy conditions on at execution.

\paragraph{Optimistic Learning.}
An action that yields high return when teammates cooperate can yield low return when they do not. Early in training, averaging over uncoordinated teammates can therefore make the better cooperative action appear worse, a trap known as relative overgeneralization \citep{survey, wei16}. Value-based optimistic methods counter this by biasing local updates toward favorable outcomes: Distributed Q-learning updates values only on improvements to track best-case teammate actions \citep{lauer}, while hysteretic and lenient learners downweight or skip negative updates to move between average and best-case outcomes \citep{hysteretic, lenient, lenientdeep}. Policy-based counterparts either clip negative improvements at zero \citep{optimappo} or upweight high-return outcomes through exponential objectives, often called risk-seeking updates \citep{zhang, rscpi}. Whereas prior work introduces optimism through separate heuristics or modified objectives, our formulation obtains optimism directly from the divergence order $\alpha$, moving continuously from ordinary expectation as $\alpha \to 0$ through marginal matching at $\alpha = 1$ to best-case outcomes as $\alpha \to \infty$, while clarifying how this continuous family differs from clipping.

\paragraph{Unifying Cooperative MARL.}
Prior work has explored partial connections across cooperative learning, including links between sequential updates and sequence models \citep{mat}, relations between entropy-regularized policies and value decomposition \citep{fop, omiga}, mirror-learning templates for sequential updates \citep{haml}, and spectrums of optimistic learners from average to best-case outcomes \citep{wei16}. Other works adopt projection perspectives, such as KL distillation from a centralized teacher to local policies \citep{a2d, agentmixer, magpo} and $\alpha$-divergence factorizations in variational inference \citep{minka}. In single-agent reinforcement learning, operator views separate policy improvement from policy projection \citep{reps, mpo, ghosh}, but do not address how multiple agents coordinate from partial local views. In coexistence and open-ended ad-hoc settings, modular policy-blending methods recombine pre-trained task and interaction policies for a single agent at execution time via log-linear products \citep{rother25a} or posterior-weighted mixtures \citep{rother25b}, rather than projecting a joint team update during training.

While prior work connects subsets of these approaches, our formulation, to our knowledge, is the first to unify value decomposition, policy gradients, sequential updates, action-conditioned policies, and optimistic learning under a single closed-form update. This perspective clarifies their shared structure and reveals how divergence order governs update schedules, environment randomness, and team-size scaling.

\section{Policy Projection Framework}
\label{sec:framework}

\begin{figure*}[t]
  \centering
  \begin{subfigure}{\textwidth}
    \centering
    \includegraphics[width=0.95\textwidth]{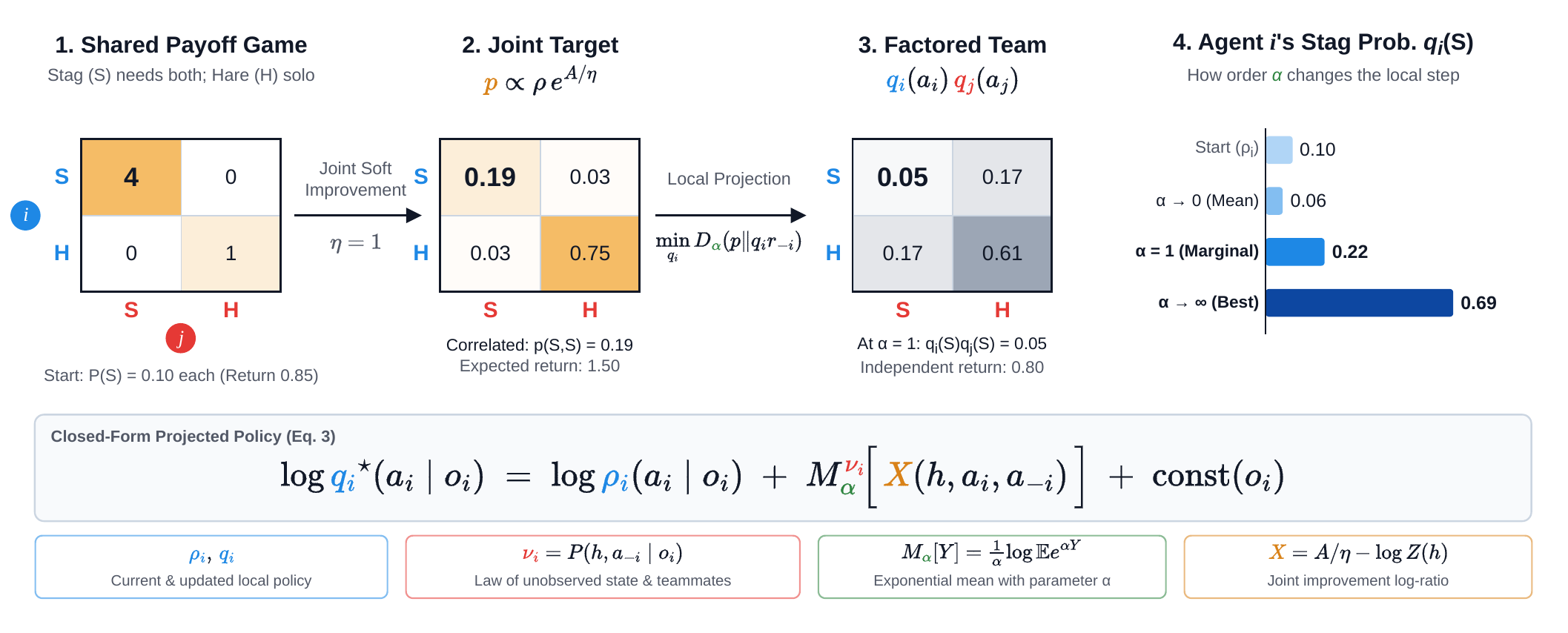}
    \caption{}
    \label{fig:overview-a}
  \end{subfigure}
  \vspace{0.35em}
  \begin{subfigure}{\textwidth}
    \centering
    \includegraphics[width=0.95\textwidth]{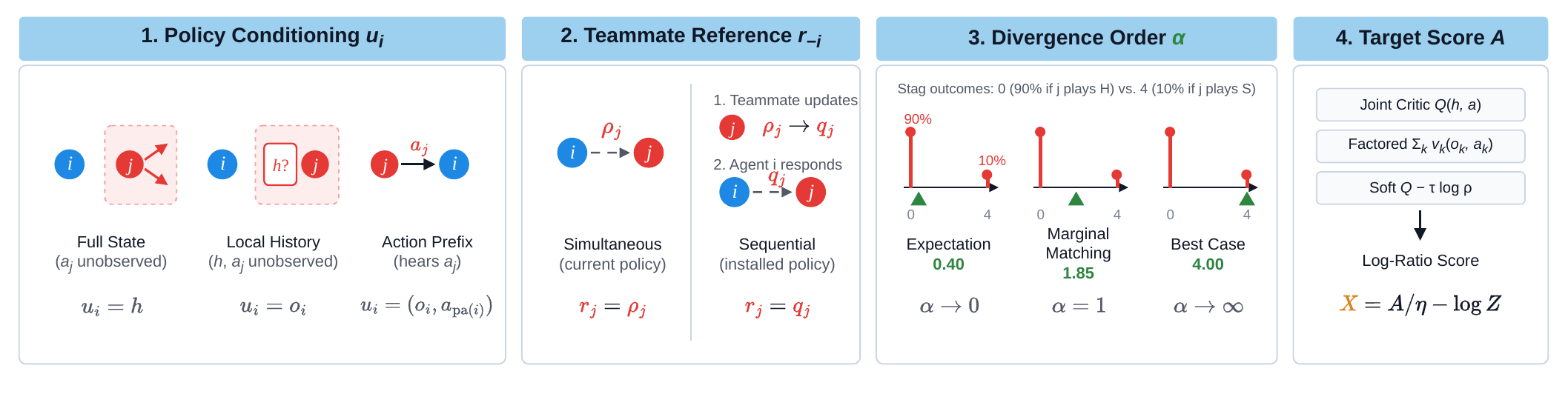}
    \caption{}
    \label{fig:overview-b}
  \end{subfigure}
  \caption{\textbf{Overview of the policy-projection framework.} \textbf{(a)} Alignment between a centralized target policy and restricted per-agent policies. \textbf{(b)} Key design choices in our formulation.}
  \label{fig:overview}
\end{figure*}

Our framework unifies cooperative multi-agent learning methods under a single objective: minimizing the expected $\alpha$-divergence between two conditional action distributions over a team's behavior. The first distribution represents an ideal centralized policy update conditioned on global information, while the second represents an executable team policy factored across individual agents. By varying how the centralized target is constructed, how teammates are modeled, and which divergence order governs the alignment, this objective encompasses a broad class of existing and new cooperative algorithms. Below we formalize this objective, show how it recovers methods across policy gradients, value decomposition, sequential updates, autoregressive policies, and optimistic learning, and use it to derive new coordination principles.

\subsection{Policy Projection}
\label{sec:projection}

Consider $n$ cooperative agents interacting in a shared Markov decision process to maximize expected discounted return. At global state or history $h$ drawn from visitation distribution $\mu$, each agent $i \in \{1, \dots, n\}$ receives local observation $o_i$ and chooses an action $a_i$ from finite action set $\mathcal{A}_i$, forming the joint action $a = (a_1, \dots, a_n)$. When agents act independently from local observations at execution, the team policy factorizes as $q(a \mid h) = \prod_{i=1}^n q_i(a_i \mid o_i)$. Let $\rho(a \mid h) = \prod_{i=1}^n \rho_i(a_i \mid o_i)$ denote the current policy before an update, with $\rho(a \mid h) > 0$.

Suppose a centralized learner could observe $h$ and update the joint action distribution without factorization constraints. Given a joint score $A(h, a)$ and regularization weight $\eta > 0$, maximizing expected score subject to a KL penalty from $\rho$ yields the closed-form target distribution:
\begin{equation}
\label{eq:joint-target}
\begin{aligned}
  &\max_{p} \; \E_{a \sim p}\big[A(h, a)\big] - \eta\,\KL\big(p(\cdot \mid h) \,\big\|\, \rho(\cdot \mid h)\big) \\
  &\quad \Longrightarrow \quad p(a \mid h) = \frac{\rho(a \mid h)\,\exp\!\big(A(h, a)/\eta\big)}{Z(h)},
\end{aligned}
\end{equation}
where $Z(h) = \sum_a \rho(a \mid h)\exp(A(h, a)/\eta)$ normalizes $p(\cdot \mid h)$ over all joint actions. Equation~\eqref{eq:joint-target} defines an energy-based policy over joint actions \citep{haarnoja17, daidu26}, in which $-A(h, a)/\eta$ is the energy of joint action $a$ and $\eta$ is the temperature. Setting $A(h, a)$ to the joint advantage $Q^\rho(h, a) - V^\rho(h)$ defines one regularized improvement step from $\rho$, setting $\rho$ uniform with $A = Q$ defines a maximum-entropy policy, and taking $\eta \to 0$ concentrates $p(\cdot \mid h)$ on greedy joint actions $\arg\max_a A(h, a)$.

In general, decentralized agents cannot execute $p(a \mid h)$ directly: $A(h, a)$ couples all $n$ actions and depends on global information $h$, so $p(a \mid h)$ does not factorize into local policies $q_i(a_i \mid o_i)$ and computing $Z(h)$ requires summing over all $\prod_{i=1}^n |\mathcal{A}_i|$ joint actions. To obtain an executable policy $q_i(a_i \mid o_i)$ for agent $i$, we hold the other agents at reference policies $r_{-i}(a_{-i} \mid h) = \prod_{j \neq i} r_j(a_j \mid o_j)$ and align the resulting team distribution with $p(\cdot \mid h)$ by minimizing the expected $\alpha$-divergence:
\begin{equation}
\label{eq:alpha-obj}
\begin{aligned}
  &\mathcal{L}_\alpha(q_i) = \\
  &\;\E_{h \sim \mu}\Big[D_\alpha\big(p(\cdot \mid h) \,\big\|\, q_i(\cdot \mid o_i)\, r_{-i}(\cdot \mid h)\big)\Big],
\end{aligned}
\end{equation}
where $D_\alpha(p \,\|\, q) = \frac{1 - \sum_a p(a)^\alpha q(a)^{1-\alpha}}{\alpha(1 - \alpha)}$ is Amari's $\alpha$-divergence for $\alpha \in (0, \infty) \setminus \{1\}$ \citep{amari85}. Taking continuous limits with respect to $\alpha$ recovers reverse KL divergence $\KL(q \,\|\, p)$ as $\alpha \to 0$ and forward KL divergence $\KL(p \,\|\, q)$ at $\alpha = 1$. Figure~\ref{fig:overview-a} illustrates this projection from the centralized target $p$ onto each agent's policy $q_i$.

Equation~\eqref{eq:alpha-obj} can be solved independently for each observation $o_i$. Define the joint log-probability ratio $X(h, a) = \log \frac{p(a \mid h)}{\rho(a \mid h)} = \frac{A(h, a)}{\eta} - \log Z(h)$. Let $\nu_i(h, a_{-i} \mid o_i) = \mu(h \mid o_i)\,\rho_{-i}(a_{-i} \mid h)$ denote the conditional distribution of $h$ and teammates' actions $a_{-i}$ given $o_i$. With teammates held at their current policies $r_{-i} = \rho_{-i}$, the unique minimizer of Equation~\eqref{eq:alpha-obj} for $\alpha > 0$ is (Appendix~\ref{app:thm1}):
\begin{equation}
\label{eq:closed-form}
\begin{aligned}
  \log q_i^\star(a_i \mid o_i)
    &= \log \rho_i(a_i \mid o_i) \\
    &\quad + M_\alpha^{\nu_i}\!\big[X(h, a_i, a_{-i})\big] + \mathrm{const}(o_i), \\
  M_\alpha^{\nu_i}[Y]
    &= \frac{1}{\alpha}\log \E_{\nu_i}\!\big[\exp(\alpha Y)\big].
\end{aligned}
\end{equation}
Here $\mathrm{const}(o_i)$ normalizes $q_i^\star(\cdot \mid o_i)$ over $a_i \in \mathcal{A}_i$, and $M_\alpha^{\nu_i}[Y]$ is the exponential mean with parameter $\alpha$ \citep{hardy34, howard72, term21}. For a general reference distribution $r_{-i}(a_{-i} \mid h) > 0$ independent of $a_i$, the minimizer becomes:
\begin{equation}
\label{eq:general-ref}
\begin{aligned}
  q_i^\star(a_i \mid o_i) &\propto \rho_i(a_i \mid o_i) \\
  &\quad \times \Bigg(\E_{\nu_i}\!\Bigg[\exp\!\big(\alpha X(h, a_i, a_{-i})\big) \\
  &\qquad\quad \times \left(\frac{r_{-i}(a_{-i} \mid h)}{\rho_{-i}(a_{-i} \mid h)}\right)^{\!1-\alpha}\Bigg]\Bigg)^{\!1/\alpha},
\end{aligned}
\end{equation}
which reduces to Equation~\eqref{eq:closed-form} when $r_{-i} = \rho_{-i}$. The same closed form holds when agent $i$ also conditions on predecessors' actions $a_{\pa(i)}$ along a directed acyclic graph, simply by replacing $o_i$ with $u_i = (o_i, a_{\pa(i)})$ (Appendix~\ref{app:thm1-dag}).

In Equation~\eqref{eq:closed-form}, the parameter $\alpha$ controls how agent $i$ aggregates outcomes across unobserved histories and teammate actions. As $\alpha \to 0$, $M_\alpha^{\nu_i}[X]$ becomes the ordinary expectation $\E_{\nu_i}[X]$, which evaluates each action by its average outcome under the current team. At $\alpha = 1$, the update simplifies to $q_i^\star(a_i \mid o_i) = \E_{h \mid o_i}[p_i(a_i \mid h)]$, where $p_i$ is agent $i$'s marginal of the joint target $p$. As $\alpha \to \infty$, $M_\alpha^{\nu_i}[X]$ approaches the maximum supported value of $X$, which evaluates each action by its best outcome when teammates cooperate. Figure~\ref{fig:overview-a} illustrates this progression on a two-agent coordination game: when cooperation is initially rare, averaging at $\alpha \to 0$ retreats toward the safe solo action, whereas increasing $\alpha$ shifts agent $i$'s update toward the higher-payoff cooperative action.

\subsection{Unifying Cooperative MARL Algorithms}
\label{sec:unification}

Equations~\eqref{eq:closed-form} and~\eqref{eq:general-ref} recover a wide range of cooperative learning algorithms through four choices: what each agent's policy conditions on, which reference policies $r_{-i}$ represent its teammates, the divergence order $\alpha$, and the target score $A(h, a)$. Figure~\ref{fig:overview-b} summarizes these choices, and Figure~\ref{fig:periodic} organizes over 25 existing methods accordingly. Table~\ref{tab:methods} details the choices for each method and states the corresponding mathematical relation, ranging from exact policy updates and objectives to policy gradients, fixed points, and greedy limits as $\eta \to 0$. We defer full derivations to Appendix~\ref{app:methods}.

\subsubsection{Representative Examples}
\label{sec:examples}

\begin{figure*}[t]
  \centering
  \includegraphics[width=0.96\textwidth]{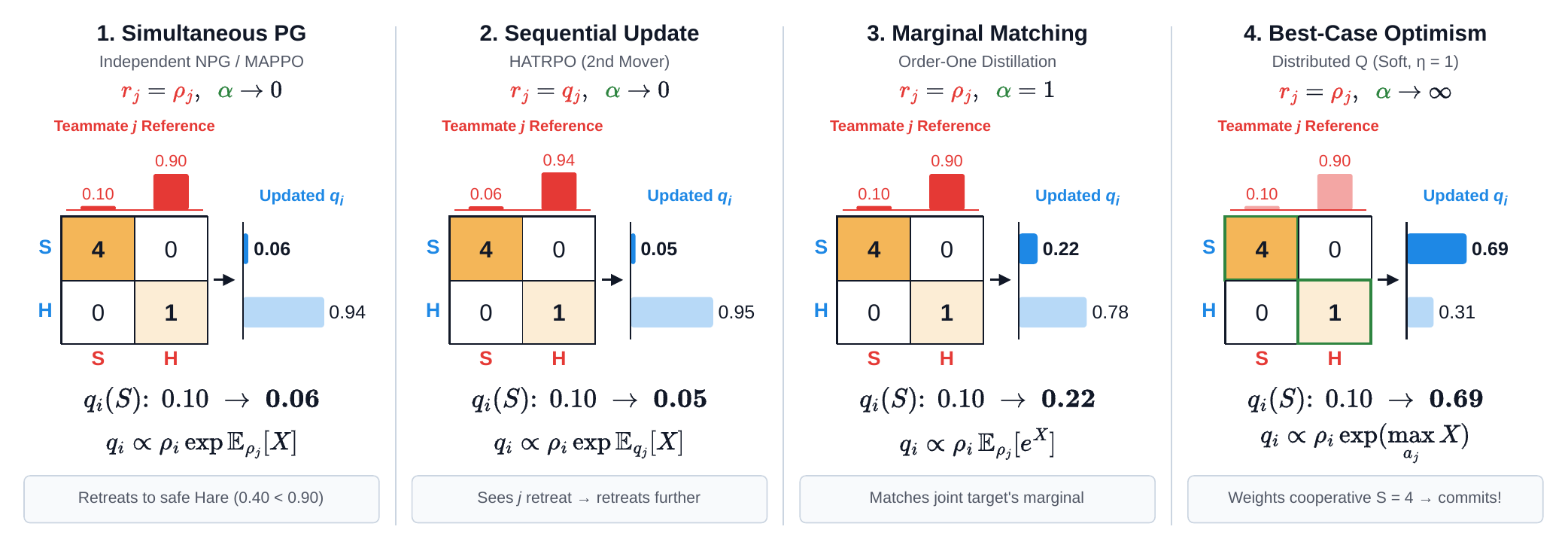}
  \caption{\textbf{Representative updates on a shared coordination state.} Varying the teammate reference $r_{-i}$ and divergence order $\alpha$ changes the teammate distribution used in agent $i$'s update and the resulting policy $q_i$.}
  \label{fig:archetypes}
\end{figure*}

We illustrate how different choices in Equations~\eqref{eq:closed-form} and~\eqref{eq:general-ref} recover the five algorithm families in Figure~\ref{fig:periodic}: simultaneous policy gradients, sequential policy updates, action-conditioned and guided policies, value decomposition, and optimistic learning. Figure~\ref{fig:archetypes} compares representative updates side by side on the same coordination state.

\paragraph{Simultaneous Policy Gradients.}
Setting $\alpha \to 0$ and holding teammates at their current policies $r_{-i} = \rho_{-i}$ reduces Equation~\eqref{eq:closed-form} to $q_i^\star(a_i \mid o_i) \propto \rho_i(a_i \mid o_i)\exp\!\big(\E_{\nu_i}[A(h, a_i, a_{-i})]/\eta\big)$. For tabular softmax policies under full state observation, this closed form is one exact step of independent natural policy gradient with step size $1/\eta$ \citep{kakade, npg}. For general parameterized policies, the gradient of Equation~\eqref{eq:alpha-obj} at $q_i = \rho_i$ and $\alpha \to 0$ matches the per-agent policy gradient at the current policy in IPPO \citep{ippo}, MAPPO \citep{mappo}, and COMA \citep{coma}. As shown in Panel~1 of Figure~\ref{fig:archetypes}, averaging against teammates that rarely cooperate shifts probability toward the safe solo action.

\paragraph{Sequential Policy Updates.}
Instead of holding all teammates at $\rho_{-i}$, sequential methods update agents one by one along an ordering $1, \dots, n$, setting $r_j = q_j$ for predecessors $j < i$ and $r_k = \rho_k$ for $k > i$. At $\alpha \to 0$, the factor $(r_{-i}/\rho_{-i})^{1-\alpha}$ in Equation~\eqref{eq:general-ref} becomes $r_{-i}/\rho_{-i}$, replacing $\rho_{-i}$ with $r_{-i}$ inside the expectation over teammates. Under full state observation, this gives $q_i^\star(a_i \mid h) \propto \rho_i(a_i \mid h)\exp\!\big(\E_{r_{-i}}[A(h, a_i, a_{-i})]/\eta\big)$, which is the exact tabular softmax step of HATRPO and defines the sequential objective of HAPPO \citep{hatrpo}. Including an entropy bonus $A(h, a) = Q(h, a) - \tau \log \rho(a \mid h)$ at $\eta = \tau$ cancels $\rho_i$ and gives $q_i^\star(a_i \mid h) \propto \exp\!\big(\E_{r_{-i}}[Q(h, a_i, a_{-i})]/\tau\big)$, the exact per-agent policy target of HASAC \citep{hasac}. As shown in Panel~2 of Figure~\ref{fig:archetypes}, sequential updates prevent conflicting steps, yet after the first agent retreats toward the safe solo action, the second agent sees even less cooperation and retreats further.

\paragraph{Action-Conditioned and Guided Policies.}
Action-conditioned methods expand each policy's input at execution from $o_i$ to $u_i = (o_i, a_{\pa(i)})$, allowing agent $i$ to observe predecessors' actions along a chain or directed acyclic graph. Under a full chain $u_i = (h, a_{1:i-1})$, the product $\prod_{i=1}^n q_i(a_i \mid h, a_{1:i-1})$ can represent any joint distribution $p(a \mid h)$. Taking $\alpha \to 0$ on this class recovers the first-order objective of MAT \citep{mat} and AR-MAPPO \citep{armappo}, while BPTA \citep{bpta} optimizes over general conditioning graphs and ACE \citep{ace} takes $\alpha \to \infty$ over undecided followers. When execution must remain decentralized on $o_i$, guided methods instead project a centralized teacher $p$ onto $q_i(a_i \mid o_i)$ via Equation~\eqref{eq:alpha-obj}. Setting $\alpha \to 0$ recovers the learner objective of MAGPO \citep{magpo}, whereas setting $\alpha = 1$ matches the teacher's marginal distribution as in A2D \citep{a2d}, shown in Panel~3 of Figure~\ref{fig:archetypes}.

\paragraph{Value Decomposition.}
Value-decomposition methods keep execution decentralized on $o_i$ and constrain the functional form of the score $A(h, a)$. When $A(h, a) = \sum_{k=1}^n v_k(o_k, a_k)$ is additive across agents, agent $i$'s term $v_i(o_i, a_i)/\eta$ factors out of the expectation in Equation~\eqref{eq:general-ref}, while all remaining terms depend only on $(h, a_{-i})$ and merge into the normalizing constant. Equation~\eqref{eq:general-ref} then simplifies to $q_i^\star(a_i \mid o_i) \propto \rho_i(a_i \mid o_i)\exp\!\big(v_i(o_i, a_i)/\eta\big)$ identically for every divergence order $\alpha$ and every positive reference $r_{-i}$. With uniform $\rho_i$ and $\eta > 0$, this closed form recovers factored maximum-entropy policies such as FOP \citep{fop}, while taking $\eta \to 0$ concentrates $q_i^\star$ on $\arg\max_{a_i} v_i(o_i, a_i)$ as in VDN \citep{vdn}. Strictly monotonic mixing in QMIX \citep{qmix} preserves the same greedy action as $\eta \to 0$ across all orders $\alpha$, and positive-weight advantage decomposition in QPLEX \citep{qplex} recovers each agent's greedy action as $\eta \to 0$ for any fixed $\alpha > 0$.

\paragraph{Optimistic Learning.}
Optimistic methods set $\alpha > 0$ in Equation~\eqref{eq:closed-form}, using the exponential mean $M_\alpha^{\nu_i}[X]$ to upweight favorable outcomes across unobserved variables. Under full state observation with $\alpha = 1$ and $\eta = 1/\beta$, Equation~\eqref{eq:joint-target} matches the optimistic auxiliary target of \citet{zhang} and Equation~\eqref{eq:closed-form} yields the per-agent score $\frac{1}{\beta}\log \E_{\rho_{-i}}[\exp(\beta A)]$, while RS-CPI applies the same exponential mean across unobserved histories and teammates \citep{rscpi}. As $\alpha \to \infty$, $M_\alpha^{\nu_i}[X]$ approaches $\max_{a_{-i}} X(h, a_i, a_{-i})$. In deterministic tasks, the converged value table of Distributed Q-learning \citep{lauer} equals $\eta$ times this $\alpha \to \infty$ score up to a constant, and taking $\eta \to 0$ recovers its greedy action. Hysteretic Q-learning \citep{hysteretic} and lenient learners \citep{lenient} match the fixed points at the two endpoints $\alpha \to 0$ and $\alpha \to \infty$, whereas advantage clipping in Optimistic MAPG \citep{optimappo} truncates negative terms at zero without exponential reweighting. Panel~4 of Figure~\ref{fig:archetypes} shows how large $\alpha$ shifts agent $i$'s update decisively toward the cooperative action.

\begin{table*}[p]
  \caption{\textbf{Policy projection unifies cooperative learning algorithms} across five families through choices of conditioning variable $u_i$, teammate reference $r_{-i}$, divergence order $\alpha$, and target score $A(h, a)$. Derivations for all entries are given in the appendix.}
  \label{tab:methods}
  \centering
  \scriptsize
  \setlength{\tabcolsep}{4pt}
  \renewcommand{\arraystretch}{1.14}
  \begin{tabularx}{\textwidth}{>{\raggedright\arraybackslash}p{1.62in} >{\raggedright\arraybackslash}p{1.24in} >{\raggedright\arraybackslash}p{1.28in} >{\raggedright\arraybackslash}X}
    \toprule
    \textbf{Method} & \textbf{Conditioning $u_i$ \& Ref.\ $r_{-i}$} & \textbf{Order $\alpha$ \& Score $A(h, a)$} & \textbf{Mathematical Relation} \\
    \midrule
    \rowcolor{bandgray}\multicolumn{4}{l}{\textbf{(A) Simultaneous Policy Gradients}} \\
    \textbf{Independent NPG} \citep{kakade, npg} (App.~\ref{app:sim}) & $u_i = h$, $r_{-i} = \rho_{-i}$ & $\alpha \to 0$, $R(a) - \tau\log\rho(a)$ & Exact per-agent update for tabular softmax policies with step size $1/\eta$ \\
    \textbf{IPPO \& MAPPO} \citep{ippo, mappo} (App.~\ref{app:sim}) & $u_i = o_i$, $r_{-i} = \rho_{-i}$ & $\alpha \to 0$, on-policy $A^\rho(h, a)$ & Optimization objective before ratio clipping and exact policy gradient at $q_i = \rho_i$ \\
    \textbf{COMA} \citep{coma} (App.~\ref{app:sim}) & $u_i = o_i$, $r_{-i} = \rho_{-i}$ & $\alpha \to 0$, counterfactual $A_i^\rho$ & Conditional mean matches $\E_{\nu_i}[A^\rho]$, yielding the exact policy gradient at $q_i = \rho_i$ \\
    \textbf{Decentralized Critic} \citep{lyu} (App.~\ref{app:sim}) & $u_i = o_i$, $r_{-i} = \rho_{-i}$ & $\alpha \to 0$, $Q^\rho(h, a)$ & Critic fixed point under on-policy TD equals the $\alpha \to 0$ aggregated score $\E_{\nu_i}[Q^\rho]$ \\
    \textbf{FACMAC} \citep{facmac} (App.~\ref{app:sim}) & $u_i = o_i$, $r_{-i} = \rho_{-i}$ & $\alpha \to 0$, factored $Q_{\mathrm{tot}}(h, a)$ & Zero-noise policy gradient limit for continuous actions sampled from current policies \\
    \textbf{MADDPG} \citep{maddpg} (App.~\ref{app:sim}) & $u_i = o_i$, replay $r_{-i}$ & $\alpha \to 0$, centralized $Q(h, a)$ & Zero-noise policy gradient limit evaluated under replay teammate actions \\
    \midrule
    \rowcolor{bandgray}\multicolumn{4}{l}{\textbf{(B) Sequential Policy Updates}} \\
    \textbf{HATRPO} \citep{hatrpo} (App.~\ref{app:seq}) & $u_i = o_i$, $r_j = q_j$ ($j < i$) & $\alpha \to 0$, $A^\rho(h, a)$ & Sequential per-agent objective and exact accepted step for tabular softmax policies \\
    \textbf{HAPPO} \citep{hatrpo} (App.~\ref{app:seq}) & $u_i = o_i$, $r_j = q_j$ ($j < i$) & $\alpha \to 0$, $A^\rho(h, a)$ & Sequential importance-weighted objective before clipping via $(r_{-i}/\rho_{-i})^{1-\alpha}$ \\
    \textbf{HASAC} \citep{hasac} (App.~\ref{app:seq}) & $u_i = h$, $r_j = q_j$ ($j < i$) & $\alpha \to 0$, $Q - \tau\log\rho$ at $\eta = \tau$ & Exact per-agent Boltzmann policy target $\exp(\E_{r_{-i}}[Q]/\tau)/Z_i$ \\
    \textbf{HAML \& MEHAML} \citep{haml, hasac} (App.~\ref{app:seq}) & $u_i = h$, $r_j = q_j$ ($j < i$) & $\alpha \to 0$, $A^\rho$ or soft $Q$ & Sequential KL-regularized projection forms an exact instance of the mirror-learning template \\
    \textbf{A2PO} \citep{a2po} (App.~\ref{app:seq}) & $u_i = o_i$, $r_j = q_j$ ($j < i$) & $\alpha \to 0$, semi-updated $A$ & Shared sequential reference structure combined with per-turn advantage re-estimation \\
    \midrule
    \rowcolor{bandgray}\multicolumn{4}{l}{\textbf{(C) Action-Conditioned and Guided Policies}} \\
    \textbf{MAT} \citep{mat} (App.~\ref{app:thm1-dag}) & $u_i = (h, a_{1:i-1})$, chain & $\alpha \to 0$, $A^\rho(h, a)$ & Full chain represents any joint $p(a \mid h)$ and matches the first-order objective before clipping \\
    \textbf{AR-MAPPO} \citep{armappo} (App.~\ref{app:thm1-dag}) & $u_i = (o_i, a_{1:i-1})$, chain & $\alpha \to 0$, $A^\rho(h, a)$ & First-order objective and policy gradient on prefix-conditioned policies \\
    \textbf{BPTA} \citep{bpta} (App.~\ref{app:dag}) & $u_i = (o_i, a_{\pa(i)})$, rev.\ DAG & $\alpha \to 0$, $A^\rho(h, a)$ & Graph policy class and successor importance ratio match Eq.~\eqref{eq:general-ref} up to follower KL drift \\
    \textbf{ACE} \citep{ace} (App.~\ref{app:thm1-dag}) & $u_i = (h, a_{1:i-1})$, suffix & $\alpha \to \infty$, sequential $Q$ & Evaluates each partial prefix by the $\alpha \to \infty$ maximum over undecided followers \\
    \textbf{MAGPO} \citep{magpo} (App.~\ref{app:dag}) & $u_i = o_i$, $r_{-i} = \rho_{-i}$ & $\alpha \to 0$, centralized guide $p$ & Exact identity between Eq.~\eqref{eq:alpha-obj} at $\alpha \to 0$ and the decentralized learner objective \\
    \textbf{A2D} \citep{a2d} (App.~\ref{app:dag}) & $u_i = o_i$, teacher $p$ & $\alpha = 1$, centralized teacher $p$ & Exact conditional marginal $q_i^\star(a_i \mid o_i) = \E_{h \mid o_i}[p_i(a_i \mid h)]$ \\
    \textbf{AgentMixer \& PTDE} \citep{agentmixer, ptde} (App.~\ref{app:dag}) & $u_i = o_i$, correlated teacher $p$ & $\alpha = 1$ vs.\ mode selection & Shared teacher-to-local distillation structure with mode-consistency constraints \\
    \midrule
    \rowcolor{bandgray}\multicolumn{4}{l}{\textbf{(D) Value Decomposition}} \\
    \textbf{FOP \& OMIGA} \citep{fop, omiga} (App.~\ref{app:prop1}) & $u_i = o_i$, any $r_{-i} > 0$ & Every $\alpha$, additive soft utilities & Exact factored Boltzmann policy $q_i^\star(a_i \mid o_i) \propto \exp(v_i(o_i, a_i)/\eta)$ at $\eta > 0$ \\
    \textbf{VDN} \citep{vdn} (App.~\ref{app:prop1}) & $u_i = o_i$, any $r_{-i} > 0$ & Every $\alpha$, $\sum_{k=1}^n v_k(o_k, a_k)$ & Order- and schedule-invariant update whose $\eta \to 0$ limit selects $\arg\max_{a_i} v_i(o_i, a_i)$ \\
    \textbf{QMIX} \citep{qmix} (App.~\ref{app:qmix}) & $u_i = o_i$, any $r_{-i} > 0$ & Every $\alpha$, monotonic $Q_{\mathrm{tot}}$ & Greedy $\eta \to 0$ limit selects $\arg\max_{a_i} v_i(o_i, a_i)$ under strict monotonicity with a margin \\
    \textbf{QPLEX} \citep{qplex} (App.~\ref{app:qmix}) & $u_i = o_i$, $r_{-i} = \rho_{-i}$ & Fixed $\alpha > 0$, duplex $Q_{\mathrm{tot}}$ & Greedy $\eta \to 0$ limit recovers each agent's optimal action under positive advantage weights \\
    \textbf{QTRAN} \citep{qtran} (App.~\ref{app:qmix}) & $u_i = o_i$, greedy consistency & $\eta \to 0$ design target & Shared greedy factorization target enforced through affine value constraints \\
    \midrule
    \rowcolor{bandgray}\multicolumn{4}{l}{\textbf{(E) Optimistic Learning}} \\
    \textbf{Risk-Seeking MARL} \citep{zhang} (App.~\ref{app:opt}) & $u_i = h$, $r_{-i} = \rho_{-i}$ & $\alpha = 1$, $Q(h, a)$ at $\eta = 1/\beta$ & Exact centralized step in Eq.~\eqref{eq:joint-target}, exponential-mean score, and shared fixed points \\
    \textbf{RS-CPI} \citep{rscpi} (App.~\ref{app:opt}) & $u_i = o_i$, $r_{-i} = \rho_{-i}$ & $\alpha > 0$, $Q(h, a)$ & Applies the exponential mean $M_\alpha^{\nu_i}$ across unobserved histories and teammate actions \\
    \textbf{Distributed Q-Learning} \citep{lauer} (App.~\ref{app:opt}) & $u_i = h$, $r_{-i} = \rho_{-i}$ & $\alpha \to \infty$, deterministic $R(a)$ & Converged value table equals $\eta\,M_\infty^{\nu_i}[X]$ up to a constant, with matching $\eta \to 0$ action \\
    \textbf{Hysteretic \& Lenient Q} \citep{hysteretic, lenient, lenientdeep} (App.~\ref{app:opt}) & $u_i = o_i$, $r_{-i} = \rho_{-i}$ & Endpoints $\alpha \to 0$ and $\alpha \to \infty$ & Fixed points coincide with $M_0^{\nu_i}$ at symmetric rates and $M_\infty^{\nu_i}$ as negative updates vanish \\
    \textbf{Optimistic MAPG} \citep{optimappo} (App.~\ref{app:thm2}) & $u_i = o_i$, $r_{-i} = \rho_{-i}$ & $\alpha \to 0$, $\max(A, 0)$ & Ordinary expectation of zero-clipped advantages, contrasted with $\alpha > 0$ in Eq.~\eqref{eq:scaling-law} \\
    \bottomrule
  \end{tabularx}
\end{table*}

\section{Coordination Properties and New Updates}
\label{sec:properties}

Beyond organizing existing methods, Equations~\eqref{eq:alpha-obj} through~\eqref{eq:general-ref} expose direct mathematical relationships among their design choices and suggest simple new update rules. Specifically, the closed-form solution shows how the divergence order $\alpha$ interacts with agent update schedules, environment randomness, and team size. Below we examine each property in turn and describe the algorithmic mechanism it motivates.

\subsection{When Sequential Updates Matter}
\label{sec:schedule}

\begin{figure*}[t]
  \centering
  \includegraphics[width=0.96\textwidth]{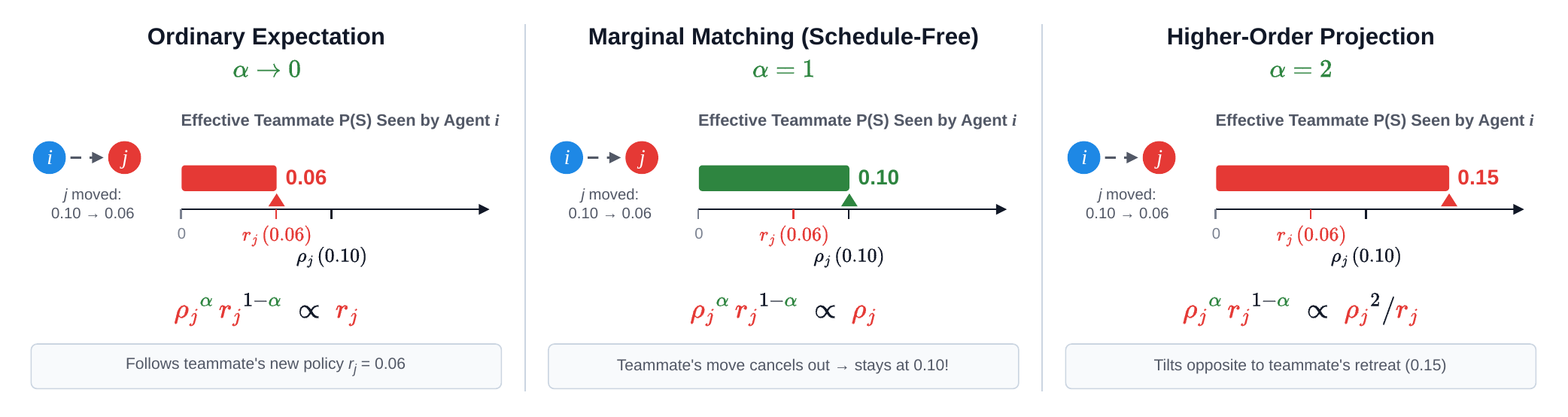}
  \caption{\textbf{Divergence order $\alpha$ governs sensitivity to update order.} When teammate $j$ updates first, agent $i$'s update follows $j$'s new policy $r_j$ as $\alpha \to 0$, becomes invariant to update order at $\alpha = 1$, and shifts in the opposite direction for $\alpha > 1$.}
  \label{fig:schedule}
\end{figure*}

A central question in cooperative MARL is when agents must update sequentially rather than in parallel. Sequential methods such as HATRPO, HAPPO, and HASAC serialize updates across all $n$ agents to prevent conflicting policy steps, whereas simultaneous methods such as MAPPO update all agents in parallel at lower computational cost \citep{mappo, hatrpo}. Equation~\eqref{eq:general-ref} connects both schedules directly through the divergence order $\alpha$: a previously updated teammate $j$ enters agent $i$'s update solely via $(r_j/\rho_j)^{1-\alpha}$, as shown in Figure~\ref{fig:schedule}. At $\alpha = 1$, this factor equals $1$ identically, so simultaneous updates and every sequential ordering yield the exact same local policies in a single parallel pass (Appendix~\ref{app:cor1}). Away from $\alpha = 1$, expanding expected improvement in the step size $\lambda = 1/\eta$ shows that sequential and simultaneous updates agree to first order and separate at second order (Appendix~\ref{app:schedule}):
\begin{equation}
\label{eq:schedule-gap}
\begin{aligned}
  \E_{\mu,\, q^{\mathrm{seq}}}[A] &- \E_{\mu,\, q^{\mathrm{sim}}}[A] \\
  &= (1 - \alpha)\,\lambda^2 \sum_{i < j} C_{ij} + O(\lambda^3),
\end{aligned}
\end{equation}
where $C_{ij} = \E_{\mu\rho}[A\,g_i g_j]$ measures pairwise interaction between agents' local advantages $g_i(o_i, a_i) = \E_{\mu\rho}[A \mid o_i, a_i]$. Equation~\eqref{eq:schedule-gap} turns the choice between parallel and sequential training into a measurable property of the task and divergence order: sequential sweeps gain over parallel updates only when $(1 - \alpha)\sum_{i < j} C_{ij} > 0$ is substantial, while choosing $\alpha \in (0, 1)$ smoothly damps sensitivity to teammates' single-step policy changes.

\subsection{The Information Cost of Decentralization}
\label{sec:decentralization}

During training, a centralized policy $p(a \mid h)$ can coordinate all actions using global information $h$, whereas deployed agents act independently from local observations $o_i$ \citep{a2d, agentmixer, magpo}. Substituting the forward-KL minimizer $q_i^\star(a_i \mid o_i) = \E_{h \mid o_i}[p_i(a_i \mid h)]$ splits the minimum KL gap between $p$ and any decentralized team into two non-negative terms (Appendix~\ref{app:decomp}):
\begin{equation}
\label{eq:kl-decomp}
\begin{aligned}
  &\min_{q_1,\dots,q_n} \E_{h \sim \mu}\!\left[\KL\!\left(p(\cdot \mid h) \,\middle\|\, \prod_{i=1}^n q_i(\cdot \mid o_i)\right)\right] \\
  &\quad = \E_{h \sim \mu}\!\big[\TC_p(a \mid h)\big] + \sum_{i=1}^n I_{\mu p}(a_i;\, h \mid o_i).
\end{aligned}
\end{equation}
The first term, $\TC_p(a \mid h) = \KL\big(p(\cdot \mid h) \,\|\, \prod_{i=1}^n p_i(\cdot \mid h)\big)$, is the total correlation \citep{watanabe60}, which measures how strongly $p$ correlates the agents' actions at $h$. The second term, $I_{\mu p}(a_i; h \mid o_i)$, is the conditional mutual information, which measures how much agent $i$'s target action depends on information in $h$ missing from $o_i$. Each term points to a direct remedy. Letting agent $i$ observe teammate $k$'s action reduces the gap in Equation~\eqref{eq:kl-decomp} by $I_{\mu p}(a_i; a_k \mid o_i)$, identifying which teammate links matter most in a sparse execution graph. Likewise, penalizing $\sum_{i=1}^n \KL\big(p_i(\cdot \mid h) \,\|\, q_i(\cdot \mid o_i)\big)$ when training a centralized teacher discourages the teacher from using state information that local agents cannot observe.

\subsection{Separating Teammates from Environment Randomness}
\label{sec:environment}

\begin{figure*}[t]
  \centering
  \includegraphics[width=0.96\textwidth]{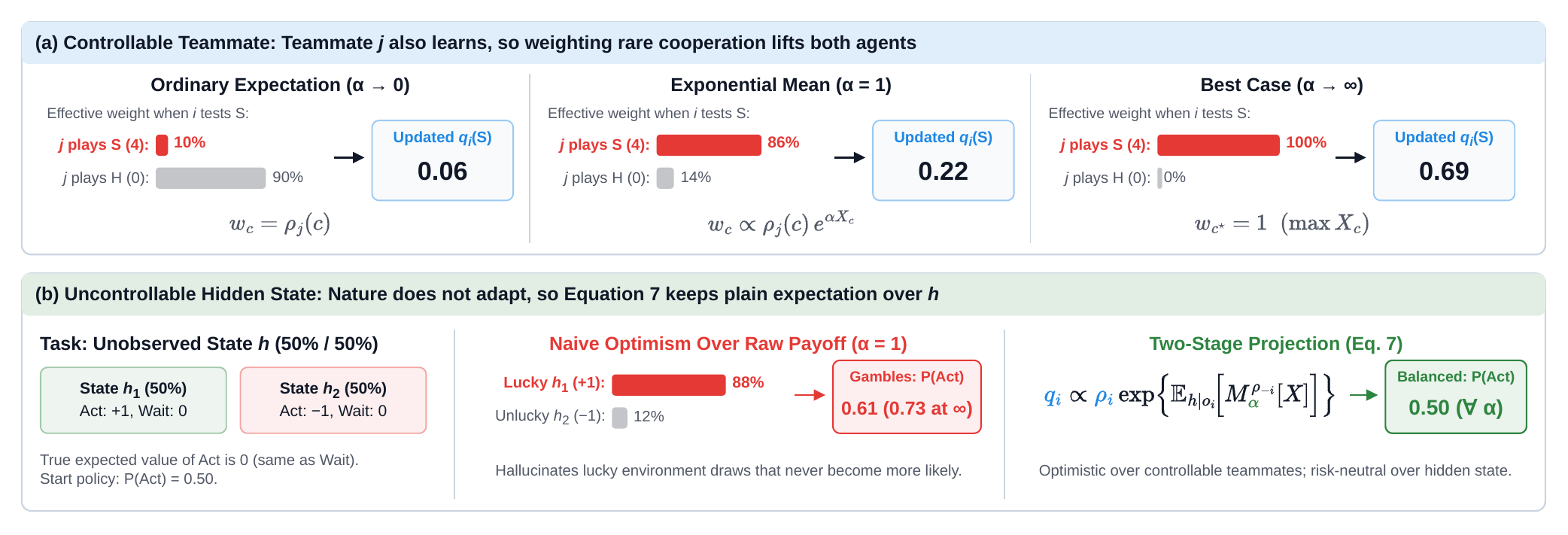}
  \caption{\textbf{Separating teammate uncertainty from hidden-state randomness.} \textbf{(a)} When uncertainty comes from a learning teammate $j$, increasing $\alpha$ upweights rare cooperative outcomes and shifts $q_i$ toward cooperation. \textbf{(b)} When uncertainty comes from a random hidden state $h$, single-stage optimism favors risky zero-mean actions, whereas the two-stage projection in Equation~\eqref{eq:two-stage} takes an ordinary expectation over $h$.}
  \label{fig:teammate-nature}
\end{figure*}

A long-standing failure mode of optimistic multi-agent learners is that they overestimate risky actions in stochastic or partially observable tasks \citep{survey}. Under partial observability, $\nu_i(h, a_{-i} \mid o_i) = \mu(h \mid o_i)\,\rho_{-i}(a_{-i} \mid h)$ combines teammates' actions $a_{-i}$ with unobserved history $h$, so applying $\alpha > 0$ directly in Equation~\eqref{eq:closed-form} treats random environment states as if they will adapt like cooperative teammates. A two-stage projection separates these two sources of uncertainty. Stage one projects $p(\cdot \mid h)$ onto an intermediate policy $\tilde{q}_i(\cdot \mid h)$ at order $\alpha > 0$ over teammates, and stage two projects $\tilde{q}_i$ onto $q_i(\cdot \mid o_i)$ via reverse KL at $\alpha \to 0$ over unobserved history, giving (Appendix~\ref{app:twostage}):
\begin{equation}
\label{eq:two-stage}
\begin{aligned}
  &q_i(a_i \mid o_i) \propto \rho_i(a_i \mid o_i) \\
  &\,\times \exp\!\Big(\E_{h \sim \mu(\cdot \mid o_i)}\!\big[M_\alpha^{\rho_{-i}(\cdot \mid h)}[X(h, a_i, a_{-i})]\big]\Big).
\end{aligned}
\end{equation}
Here $M_\alpha$ applies optimism only over teammates $a_{-i}$ at each $h$, whereas the outer expectation averages over $h \mid o_i$. Figure~\ref{fig:teammate-nature} illustrates the difference: when an action has zero expected return across a random hidden state $h$, single-stage Equation~\eqref{eq:closed-form} overweights favorable realizations of $h$, whereas Equation~\eqref{eq:two-stage} evaluates $h \mid o_i$ in expectation. With a centralized critic $Q(h, a)$, Equation~\eqref{eq:two-stage} is implemented by estimating the exponential mean over $K$ sampled teammate actions at each history $h$ and averaging that score across histories in the batch.

\subsection{Scaling Optimism with Team Size}
\label{sec:scaling}

\begin{figure*}[t]
  \centering
  \includegraphics[width=0.96\textwidth]{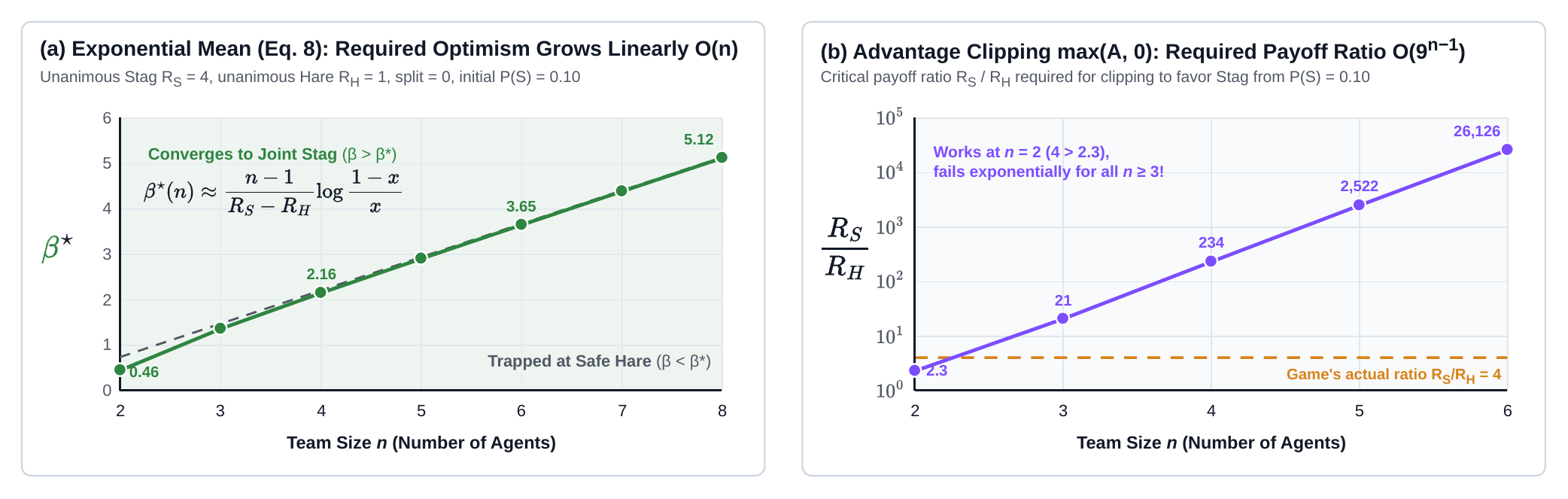}
  \caption{\textbf{Team-size scaling in $n$-agent coordination traps.} \textbf{(a)} Under the exponential mean in Equation~\eqref{eq:scaling-law}, the critical threshold $\beta^\star(n)$ needed to escape the safe equilibrium grows linearly with team size $n$. \textbf{(b)} Under positive-part advantage clipping $\max(A, 0)$, escaping from the same initialization requires the reward ratio $R_S / R_H$ to grow exponentially with $n$.}
  \label{fig:scaling}
\end{figure*}

Coordinating a large team becomes difficult when success requires all $n$ agents to align at once. Consider an $n$-agent Stag Hunt game: choosing Stag $S$ pays $R_S$ only when all $n$ agents choose $S$, choosing Hare $H$ unanimously pays $R_H < R_S$, and any split choice pays $0$. Suppose each agent initially chooses $S$ with probability $x < \tfrac{1}{2}$, so all $n - 1$ teammates cooperate simultaneously with exponentially small probability $x^{n-1}$. In Equation~\eqref{eq:closed-form}, setting $\beta = \alpha/\eta$ weights each outcome $R$ by $\exp(\beta R)$ inside the exponential mean. Simultaneous updates raise $q_i^\star(S)$ above $x$ and converge to unanimous cooperation if and only if (Appendix~\ref{app:thm2}):
\begin{equation}
\label{eq:scaling-law}
\begin{aligned}
  &\frac{\exp(\beta R_S) - 1}{\exp(\beta R_H) - 1} > \left(\frac{1 - x}{x}\right)^{\!n-1} \\
  &\;\Longrightarrow\; \beta^\star(n) = \frac{n - 1}{R_S - R_H}\log\!\left(\frac{1 - x}{x}\right) \\
  &\qquad\qquad\quad + O\!\big(e^{-\beta^\star R_H}\big).
\end{aligned}
\end{equation}
The exponential weight $\exp(\beta R_S)$ offsets the exponentially small probability $x^{n-1}$, so the critical threshold $\beta^\star(n)$ grows only linearly with team size $n$ in Figure~\ref{fig:scaling}a. By contrast, clipping negative advantages via $\max(A, 0)$ \citep{optimappo} sets failed cooperation to zero without exponentially boosting $R_S$, requiring the reward ratio $R_S / R_H$ itself to grow exponentially as $((1 - x)/x)^{n-1}$ in Figure~\ref{fig:scaling}b. Likewise, while summing over all joint teammate actions scales as $|\mathcal{A}|^{n-1}$, a critic with pairwise agent interactions factors the exponential mean across independent teammates in $O(n|\mathcal{A}|^2)$ time, as derived in Appendix~\ref{app:pairwise}.

\section{Conclusion}
\label{sec:conclusion}

In summary, we have shown that a single policy-projection equation unifies a broad class of cooperative multi-agent reinforcement learning methods. Our derivations connect over 25 algorithms across policy gradients, sequential updates, action-conditioned and guided policies, value decomposition, and optimistic learning. Beyond unifying existing methods, this shared formulation allows techniques from one family to transfer naturally to another and yields new coordination principles governing update order, environment randomness, and team-size scaling. We believe the methods studied here represent only a fraction of those that can be viewed through policy projection, and we hope this perspective encourages closer exchange of ideas across multi-agent and machine learning.

% ...
%

\bibliography{references}
\bibliographystyle{icml2027}

\newpage
\appendix
\onecolumn

\section{Notation and Symbol Reference}
\label{app:notation}

Table~\ref{tab:notation} summarizes all symbols used across the main paper and the step-by-step derivations below, together with their concrete values in the running $2 \times 2$ Stag Hunt verification example ($R(S,S) = 4$, $R(S,H) = R(H,S) = 0$, $R(H,H) = 1$, initial symmetric policy $\rho_1(S) = \rho_2(S) = 0.10$, and temperature $\eta = 1$).

\begin{table}[h]
  \caption{\textbf{Notation and symbol reference card.} Every symbol carries the same meaning in the main paper and throughout Appendices~\ref{app:toolkit}--\ref{app:properties}.}
  \label{tab:notation}
  \centering
  \small
  \setlength{\tabcolsep}{5pt}
  \renewcommand{\arraystretch}{1.18}
  \begin{tabularx}{\textwidth}{>{\raggedright\arraybackslash}p{1.22in} >{\raggedright\arraybackslash}X >{\raggedright\arraybackslash}p{1.45in} >{\raggedright\arraybackslash}p{1.65in}}
    \toprule
    \textbf{Symbol} & \textbf{Meaning} & \textbf{Mathematical Object} & \textbf{$2\times 2$ Stag Hunt Value} \\
    \midrule
    $n,\, i,\, -i$ & Team size, focal agent $i$, and all teammates other than $i$ & Indices $i \in \{1,\dots,n\}$ & $n = 2,\; i = 1,\; -i = \{2\}$ \\
    $h,\, \mu(h)$ & Global environment state/history and its visitation distribution & $\mu(h) > 0,\; \sum_h \mu(h) = 1$ & Single state ($|\mathcal{H}| = 1,\; \mu = 1$) \\
    $o_i = \omega_i(h)$ & Local observation (or local history) visible to agent $i$ & Deterministic map of $h$ & Constant ($o_i = \varnothing$) \\
    $a = (a_i, a_{-i})$ & Joint action: agent $i$'s action $a_i$ and teammates' $a_{-i}$ & Tuple in $\mathcal{A}_1 \times \dots \times \mathcal{A}_n$ & $a_i \in \{S, H\}$ \\
    $\rho_i(a_i \mid o_i)$ & Agent $i$'s current (pre-update) local policy & Simplex row ($\sum_{a_i} \rho_i = 1$) & $\rho_i(S) = 0.10,\; \rho_i(H) = 0.90$ \\
    $\rho(a \mid h)$ & Current joint team policy $\prod_{k=1}^n \rho_k(a_k \mid o_k)$ & Product distribution over $a$ & $\rho(S,S) = 0.01,\; \rho(H,H) = 0.81$ \\
    $A(h, a)$ & Target score (e.g., advantage $Q^\rho(h,a) - V^\rho(h)$) & Real scalar in reward units & $R(S,S) = 4,\; R(H,H) = 1,\; V^\rho = 0.85$ \\
    $\eta,\, \lambda = 1/\eta$ & KL temperature $\eta > 0$ and step size $\lambda = 1/\eta$ & Positive scalar & $\eta = 1,\; \lambda = 1$ \\
    $p(a \mid h)$ & Centralized joint target $\rho(a \mid h)e^{A(h,a)/\eta} / Z(h)$ & Joint distribution over $a$ & $p(S,S) = 0.1865,\; p(H,H) = 0.7520$ \\
    $X(h, a)$ & Joint log-probability ratio $\log\frac{p(a\mid h)}{\rho(a\mid h)} = \frac{A(h,a)}{\eta} - \log Z(h)$ & Real-valued score & $A(a) - \log(1.9462)$ \\
    $q_i(a_i \mid o_i)$ & Agent $i$'s candidate or updated local policy & Simplex row to solve for & $q_i^\star(S) \in \{0.063, 0.217, 0.691\}$ \\
    $r_{-i}(a_{-i} \mid h)$ & Reference distribution at which teammates are held & Distribution over $a_{-i}$ & $\rho_j$ (simult.) or $q_j$ (seq.) \\
    $\nu_i(h, a_{-i} \mid o_i)$ & Conditional law of unobserved variables $\mu(h \mid o_i)\rho_{-i}(a_{-i} \mid h)$ & Probability law at fixed $o_i$ & $\nu_i(a_j=S) = 0.10,\; \nu_i(a_j=H) = 0.90$ \\
    $\alpha,\, \beta = \alpha/\eta$ & Divergence / exponential-mean order $\alpha \ge 0$; reward-unit order $\beta$ & Non-negative scalar & $\alpha \in \{0, 1, \infty\}$ \\
    \bottomrule
  \end{tabularx}
\end{table}

\section{Self-Contained Mathematical Toolkit}
\label{app:toolkit}

Every proof in this paper relies only on elementary calculus, finite sums, and Lagrange multipliers on the probability simplex. We assemble all recurring identities and optimization templates below so that every subsequent derivation can be verified line by line.

\subsection{Marginalization, Conditioning, and Product Policies}
\label{app:tk-prob}

Let $(U, V)$ have a joint probability mass function $P(u, v) \ge 0$ summing to $1$.
\begin{itemize}
  \item \textbf{Marginalization and conditioning.} The marginal probability is $P(u) = \sum_v P(u, v)$, and whenever $P(u) > 0$, the conditional probability is $P(v \mid u) = P(u, v) / P(u)$, giving the chain rule $P(u, v) = P(u)\,P(v \mid u)$.
  \item \textbf{Factoring out constants.} Any factor $f(u)$ independent of the summation index $v$ pulls outside the sum: $\sum_v f(u)\,g(u, v) = f(u)\sum_v g(u, v)$.
  \item \textbf{Product policies.} Decentralized execution implies $q(a_1, a_2 \mid h) = q_1(a_1 \mid o_1)\,q_2(a_2 \mid o_2)$, so sums over joint actions factor:
  \[
    \sum_{a_1, a_2} q_1(a_1)\,q_2(a_2) = \Big(\sum_{a_1} q_1(a_1)\Big)\Big(\sum_{a_2} q_2(a_2)\Big) = 1 \times 1 = 1.
  \]
\end{itemize}

\subsection{Expectations, Jensen's Inequality, and Taylor Expansions}
\label{app:tk-taylor}

For probability weights $w(c) \ge 0$ with $\sum_c w(c) = 1$, the expectation of $Y(c)$ is $\E_w[Y] = \sum_c w(c)\,Y(c)$ and its variance is $\Var_w(Y) = \E_w[(Y - \E_w[Y])^2] = \E_w[Y^2] - (\E_w[Y])^2 \ge 0$. Since $\frac{d^2}{dx^2}\ln x = -1/x^2 < 0$ (strict concavity), Jensen's inequality states that for any positive random variable $W$,
\[
  \log \E_w[W] \ge \E_w[\log W],
\]
with equality if and only if $W(c)$ is constant on all $c$ with $w(c) > 0$.

Every small-parameter limit ($\alpha \to 0$, $\alpha \to 1$, or step size $\lambda \to 0$) uses three standard Taylor expansions around $0$:
\begin{align*}
  e^u &= 1 + u + \tfrac{1}{2}u^2 + O(u^3), &
  \log(1 + \delta) &= \delta - \tfrac{1}{2}\delta^2 + O(\delta^3), \\
  x^\varepsilon &= e^{\varepsilon \log x} = 1 + \varepsilon \log x + \tfrac{1}{2}\varepsilon^2(\log x)^2 + O(\varepsilon^3).
\end{align*}

\subsection{Simplex Optimization via Lagrange Multipliers}
\label{app:tk-lagrange}

Optimizing a smooth objective over a discrete probability vector $q = (q(1), \dots, q(K))$ subject to $\sum_{b=1}^K q(b) = 1$ introduces a scalar Lagrange multiplier $\gamma \in \mathbb{R}$ for the constraint $\sum_{b=1}^K q(b) - 1 = 0$, sets $\partial \mathcal{L} / \partial q(b) = 0$ for each $b$, and normalizes to determine $\gamma$. Two master optimization templates power all closed-form projections in this paper.

\begin{lemma}[Template A: KL / Entropy-Regularized Simplex Minimization]
\label{lem:template-a}
Given positive weights $W(b) > 0$ for $b \in \{1, \dots, K\}$, the unique minimizer of $\sum_{b=1}^K q(b)\log\frac{q(b)}{W(b)}$ over the probability simplex $\{q \ge 0 : \sum_{b=1}^K q(b) = 1\}$ is
\[
  q^\star(b) = \frac{W(b)}{\sum_{b'=1}^K W(b')}.
\]
\end{lemma}
\begin{proof}
Form the Lagrangian $\mathcal{L}(q, \gamma) = \sum_{b=1}^K q(b)\big(\log q(b) - \log W(b)\big) + \gamma\big(\sum_{b=1}^K q(b) - 1\big)$.
\begin{enumerate}
  \item Differentiate the $b$-th term with respect to $q(b)$ via the product rule and $(\log q)' = 1/q$ (all $b' \neq b$ terms have zero derivative):
  \[
    \frac{\partial \mathcal{L}}{\partial q(b)} = \big(\log q(b) - \log W(b)\big) + q(b)\cdot\frac{1}{q(b)} + \gamma = 0.
  \]
  \item Simplify $q(b)/q(b) = 1$ and isolate $\log q(b)$:
  \[
    \log q(b) = \log W(b) - (1 + \gamma).
  \]
  \item Exponentiate both sides: $q(b) = W(b)\,e^{-(1+\gamma)}$, where $e^{-(1+\gamma)} > 0$ is independent of $b$.
  \item Enforce $\sum_{b=1}^K q(b) = 1$ to obtain $e^{-(1+\gamma)} = 1 / \sum_{b'=1}^K W(b')$, yielding $q^\star(b) = W(b) / \sum_{b'=1}^K W(b')$.
\end{enumerate}
Because $\frac{\partial^2 \mathcal{L}}{\partial q(b)^2} = \frac{1}{q(b)} > 0$ on the positive orthant, this stationary point is the unique global minimum.
\end{proof}

\begin{lemma}[Template B: Power-Law Simplex Minimization]
\label{lem:template-b}
Given positive weights $T(b) > 0$ for $b \in \{1, \dots, K\}$ and $\alpha \in (0, \infty) \setminus \{1\}$, the unique minimizer of
\[
  f(q) = \frac{1 - \sum_{b=1}^K T(b)\,q(b)^{1-\alpha}}{\alpha(1 - \alpha)}
\]
over the probability simplex $\{q \ge 0 : \sum_{b=1}^K q(b) = 1\}$ is
\[
  q^\star(b) = \frac{T(b)^{1/\alpha}}{\sum_{b'=1}^K T(b')^{1/\alpha}}.
\]
\end{lemma}
\begin{proof}
Form the Lagrangian $\mathcal{L}(q, \gamma) = \frac{1}{\alpha(1-\alpha)} - \frac{1}{\alpha(1-\alpha)}\sum_{b=1}^K T(b)\,q(b)^{1-\alpha} + \gamma\big(\sum_{b=1}^K q(b) - 1\big)$.
\begin{enumerate}
  \item Differentiate $q(b)^{1-\alpha}$ using the power rule $\frac{d}{dq}q^{1-\alpha} = (1-\alpha)q^{-\alpha}$:
  \[
    \frac{\partial \mathcal{L}}{\partial q(b)} = -\frac{1}{\alpha(1-\alpha)}\,T(b)\,(1-\alpha)\,q(b)^{-\alpha} + \gamma = 0.
  \]
  \item Cancel $(1-\alpha)$ in numerator and denominator, move $\gamma$ across, and invert $q(b)^{-\alpha} = 1/q(b)^\alpha$:
  \[
    -\frac{1}{\alpha}\,T(b)\,q(b)^{-\alpha} + \gamma = 0 \quad\Longrightarrow\quad q(b)^\alpha = \frac{T(b)}{\alpha\gamma}.
  \]
  \item Raise both sides to the power $1/\alpha$: $q(b) = (\alpha\gamma)^{-1/\alpha}\,T(b)^{1/\alpha}$.
  \item Normalize using $\sum_{b=1}^K q(b) = 1$ to obtain $q^\star(b) = T(b)^{1/\alpha} / \sum_{b'=1}^K T(b')^{1/\alpha}$.
\end{enumerate}
Computing the second derivative gives $\frac{\partial^2 f}{\partial q(b)^2} = T(b)\,q(b)^{-\alpha - 1} > 0$ for \emph{both} $0 < \alpha < 1$ and $\alpha > 1$, confirming strict convexity and uniqueness of the global minimum.
\end{proof}

\subsection{KL Divergence, Amari's \texorpdfstring{$\alpha$}{Alpha}-Divergence, and Comparison with R\'enyi Divergence}
\label{app:tk-div}

For distributions $p$ and $v$ over joint actions $a$, the Kullback--Leibler divergence $\KL(p \,\|\, v) = \sum_a p(a)\log\frac{p(a)}{v(a)} \ge 0$ is non-negative by Jensen's inequality applied to $-\log(v/p)$. Reverse KL $\KL(v \,\|\, p)$ heavily penalizes $v(a) > 0$ where $p(a) \approx 0$ and is therefore \emph{mode-seeking} (zero-forcing), whereas forward KL $\KL(p \,\|\, v)$ penalizes $v(a) \approx 0$ wherever $p(a) > 0$ and is \emph{mode-covering} (mass-covering).

Amari's $\alpha$-divergence \citep{amari85, amari, minka},
\[
  D_\alpha(p \,\|\, v) = \frac{1 - \sum_a p(a)^\alpha v(a)^{1-\alpha}}{\alpha(1-\alpha)}, \qquad \alpha \in (0, \infty) \setminus \{1\},
\]
interpolates smoothly between both endpoints:
\begin{enumerate}
  \item \textbf{Limit $\alpha \to 0$ (Reverse KL).} Factor out $v(a)$ and apply $x^\alpha = 1 + \alpha\log x + O(\alpha^2)$ to $x = p(a)/v(a)$:
  \[
    p(a)^\alpha v(a)^{1-\alpha} = v(a)\left(\frac{p(a)}{v(a)}\right)^\alpha = v(a)\left[1 + \alpha\log\frac{p(a)}{v(a)} + O(\alpha^2)\right].
  \]
  Summing over $a$ and flipping the sign via $\log(p/v) = -\log(v/p)$ yields
  \[
    \sum_a p(a)^\alpha v(a)^{1-\alpha} = \underbrace{\sum_a v(a)}_{=\,1} - \alpha \sum_a v(a)\log\frac{v(a)}{p(a)} + O(\alpha^2) = 1 - \alpha\,\KL(v \,\|\, p) + O(\alpha^2).
  \]
  Substituting into $D_\alpha$, canceling $1 - 1$, and dividing by $\alpha$ gives
  \[
    \lim_{\alpha \to 0} D_\alpha(p \,\|\, v) = \lim_{\alpha \to 0}\frac{\alpha\,\KL(v \,\|\, p) + O(\alpha^2)}{\alpha(1-\alpha)} = \KL(v \,\|\, p).
  \]
  \item \textbf{Limit $\alpha \to 1$ (Forward KL).} Set $\varepsilon = 1 - \alpha$ and factor out $p(a)$:
  \[
    p(a)^\alpha v(a)^{1-\alpha} = p(a)\left(\frac{v(a)}{p(a)}\right)^{1-\alpha} = p(a)\left[1 + (1-\alpha)\log\frac{v(a)}{p(a)} + O\big((1-\alpha)^2\big)\right].
  \]
  Summing over $a$ using $\sum_a p(a) = 1$, substituting into $D_\alpha$, and canceling $(1-\alpha)$ gives
  \[
    \lim_{\alpha \to 1} D_\alpha(p \,\|\, v) = \lim_{\alpha \to 1}\frac{(1-\alpha)\sum_a p(a)\log\frac{p(a)}{v(a)} + O\big((1-\alpha)^2\big)}{\alpha(1-\alpha)} = \KL(p \,\|\, v).
  \]
\end{enumerate}

\begin{remark}[Why Amari's $D_\alpha$ rather than R\'enyi's divergence $R_\alpha$?]
R\'enyi's divergence wraps a logarithm around the sum: $R_\alpha(p \,\|\, v) = \frac{1}{\alpha - 1}\log \sum_a p(a)^\alpha v(a)^{1-\alpha}$. On a \emph{single} fully observed state $h$, minimizing $R_\alpha$ and minimizing $D_\alpha$ yield identical minimizers because $\log$ is strictly increasing. Under \emph{partial observability}, however, the objective averages over histories via $\E_{h \sim \mu}[D(p(\cdot \mid h) \,\|\, q_i(\cdot \mid o_i)\,r_{-i}(\cdot \mid h))]$. Because Amari's $D_\alpha$ is \emph{linear} in $\sum_a p^\alpha v^{1-\alpha}$, the outer expectation $\E_{h \mid o_i}$ moves directly inside the sum over $a_i$, enabling Lemma~\ref{lem:template-b} to produce a closed-form minimizer. In R\'enyi's expected objective $\E_{h \mid o_i}[\log \sum_a \dots]$, the logarithm sits between $\E_{h \mid o_i}$ and $\sum_{a_i}$, coupling indistinguishable histories and breaking closed-form separation (for example, at $\alpha = 3$ across two indistinguishable states sharing an observation, the R\'enyi gradient evaluated at the Amari closed-form solution is non-zero, $+0.0692$).
\end{remark}

\subsection{Properties of the Exponential Mean \texorpdfstring{$M_\alpha^\nu[Y]$}{M\_alpha\textasciicircum nu[Y]}}
\label{app:tk-emean}

Given probability weights $\nu(c)$ and real scores $Y(c)$, the \emph{exponential mean} \citep{hardy34, howard72, bental} of order $\alpha > 0$ is $M_\alpha^\nu[Y] = \frac{1}{\alpha}\log\E_\nu[e^{\alpha Y}]$. We record its key properties:

\begin{enumerate}
  \item \textbf{Small-$\alpha$ variance expansion ($\alpha \to 0$).} Expanding $e^{\alpha Y}$ around $0$ and using linearity of expectation gives
  \[
    \E_\nu[e^{\alpha Y}] = 1 + \alpha\E_\nu[Y] + \tfrac{1}{2}\alpha^2 \E_\nu[Y^2] + O(\alpha^3).
  \]
  Applying $\log(1 + \delta) = \delta - \tfrac{1}{2}\delta^2 + O(\delta^3)$ with $\delta = \alpha\E_\nu[Y] + \tfrac{1}{2}\alpha^2\E_\nu[Y^2]$ yields
  \[
    \log \E_\nu[e^{\alpha Y}] = \alpha\E_\nu[Y] + \tfrac{1}{2}\alpha^2 \E_\nu[Y^2] - \tfrac{1}{2}\alpha^2\big(\E_\nu[Y]\big)^2 + O(\alpha^3).
  \]
  Dividing by $\alpha$ gives
  \begin{equation}
  \label{eq:app-var-exp}
    M_\alpha^\nu[Y] = \E_\nu[Y] + \frac{\alpha}{2}\Var_\nu(Y) + O(\alpha^2),
  \end{equation}
  so $\lim_{\alpha \to 0} M_\alpha^\nu[Y] = \E_\nu[Y]$ with non-negative leading correction $\frac{\alpha}{2}\Var_\nu(Y)$.
  \item \textbf{Large-$\alpha$ supremum limit ($\alpha \to \infty$).} Let $y^\star = \max_{c:\,\nu(c) > 0} Y(c)$, $S^\star = \{c : Y(c) = y^\star\}$, and $\nu(S^\star) = \sum_{c \in S^\star}\nu(c) > 0$. Factoring $e^{\alpha y^\star}$ out of the sum gives
  \begin{align*}
    M_\alpha^\nu[Y]
      &= \frac{1}{\alpha}\log\!\left(e^{\alpha y^\star}\!\left[\nu(S^\star) + \sum_{c \notin S^\star} \nu(c)\,e^{\alpha(Y(c) - y^\star)}\right]\right) \\
      &= y^\star + \frac{1}{\alpha}\log\!\Big[\nu(S^\star) + o(1)\Big] \;\xrightarrow{\alpha \to \infty}\; y^\star,
  \end{align*}
  since $Y(c) - y^\star < 0$ for all $c \notin S^\star$ implies $e^{\alpha(Y(c) - y^\star)} \to 0$ and $\frac{1}{\alpha}\log\nu(S^\star) \to 0$.
  \item \textbf{Tower property.} If $\nu(h, a_{-i}) = \mu(h)\,\rho_{-i}(a_{-i} \mid h)$ and $Y_\alpha(h) = M_\alpha^{\rho_{-i}(\cdot \mid h)}[X(h, a_{-i})]$, then $e^{\alpha Y_\alpha(h)} = \E_{\rho_{-i}(\cdot \mid h)}[e^{\alpha X}]$ and
  \[
    M_\alpha^\mu\!\big[Y_\alpha(h)\big] = \frac{1}{\alpha}\log \E_{h \sim \mu}\!\Big[\E_{\rho_{-i}(\cdot \mid h)}[e^{\alpha X}]\Big] = \frac{1}{\alpha}\log \E_\nu[e^{\alpha X}] = M_\alpha^\nu[X].
  \]
  \item \textbf{Shift equivariance and unit rescaling.} For any constant $c$ independent of the averaged variables, $M_\alpha^\nu[Y + c] = M_\alpha^\nu[Y] + c$ (since $e^{\alpha(Y+c)} = e^{\alpha c}e^{\alpha Y}$), and for any $\eta > 0$, $\frac{1}{\eta}M_{\alpha/\eta}^\nu[A] = M_\alpha^\nu[A/\eta]$.
\end{enumerate}

\section{Core Projection Formulation and Main Theorems}
\label{app:core}

\subsection{Derivation of the Unconstrained Joint Soft Improvement Step}
\label{app:joint}

Fix a global state or history $h$ with current policy $\rho(\cdot \mid h) > 0$, joint score $A(h, a)$, and temperature $\eta > 0$. The centralized KL-regularized improvement problem in Equation~\eqref{eq:joint-target} writes explicitly as
\begin{align*}
  &\max_{v(\cdot \mid h)} \sum_a v(a \mid h)\,A(h, a) - \eta \sum_a v(a \mid h)\log\frac{v(a \mid h)}{\rho(a \mid h)} \\
  &\quad = -\eta\,\min_{v(\cdot \mid h)} \sum_a v(a \mid h)\log\frac{v(a \mid h)}{\rho(a \mid h)\,e^{A(h, a)/\eta}},
\end{align*}
where we factored out $-\eta$ (turning $\max$ into $\min$) and absorbed $-A(h, a)/\eta = -\log(e^{A(h, a)/\eta})$ into the denominator inside the logarithm. Applying Lemma~\ref{lem:template-a} directly with $W(a) = \rho(a \mid h)\,e^{A(h, a)/\eta}$ yields the unique closed-form target:
\[
  p(a \mid h) = \frac{\rho(a \mid h)\,e^{A(h, a)/\eta}}{Z(h)}, \qquad Z(h) = \sum_{a'} \rho(a' \mid h)\,e^{A(h, a')/\eta}.
\]
Furthermore, $p(\cdot \mid h)$ is invariant to any action-independent baseline shift $\tilde{A}(h, a) = A(h, a) + c(h)$, because $e^{c(h)/\eta}$ factors out of both numerator and denominator:
\[
  \frac{\rho(a \mid h)\,e^{(A(h, a) + c(h))/\eta}}{\sum_{a'} \rho(a' \mid h)\,e^{(A(h, a') + c(h))/\eta}} = \frac{e^{c(h)/\eta}\,\rho(a \mid h)\,e^{A(h, a)/\eta}}{e^{c(h)/\eta}\,Z(h)} = p(a \mid h).
\]

\begin{remark}[Numerical verification of $p(a)$ on the $2 \times 2$ Stag Hunt]
With payoffs $R(S,S) = 4$, $R(S,H) = R(H,S) = 0$, $R(H,H) = 1$, current policy $\rho_1(S) = \rho_2(S) = 0.10$ (so $\rho(S,S) = 0.01$, $\rho(S,H) = \rho(H,S) = 0.09$, $\rho(H,H) = 0.81$), and $\eta = 1$, baseline invariance lets us use $R(a)$ directly. The unnormalized weights $\tilde{w}(a) = \rho(a)\,e^{R(a)}$ are $\tilde{w}(S,S) = 0.01\,e^4 = 0.5459815$, $\tilde{w}(S,H) = \tilde{w}(H,S) = 0.09$, and $\tilde{w}(H,H) = 0.81\,e^1 = 2.2018083$, summing to $\tilde{Z} = 2.9277898$. Normalizing gives $p(S,S) = 0.18648$, $p(S,H) = p(H,S) = 0.03074$, and $p(H,H) = 0.75204$ (matching Figure~\ref{fig:overview-a}: $0.19, 0.03, 0.03, 0.75$). Expected return rises from $V^\rho = 0.850$ to $0.18648(4) + 0.75204(1) = 1.49797$.
\end{remark}

\subsection{Proof of Local \texorpdfstring{$\alpha$}{Alpha}-Projection (Equations (3) and (4))}
\label{app:thm1}

\begin{theorem}[Closed-Form Local $\alpha$-Projection]
\label{thm:local-proj}
Assume finite history and action spaces with $\mu(h) > 0$, $\rho(a \mid h) = \prod_{k=1}^n \rho_k(a_k \mid o_k) > 0$, and positive teammate reference $r_{-i}(a_{-i} \mid h) > 0$ independent of $a_i$. Let $X(h, a) = \log\frac{p(a \mid h)}{\rho(a \mid h)} = \frac{A(h, a)}{\eta} - \log Z(h)$ and $\nu_i(h, a_{-i} \mid o_i) = \mu(h \mid o_i)\,\rho_{-i}(a_{-i} \mid h)$. Then for every $\alpha > 0$, the unique minimizer of $\mathcal{L}_\alpha(q_i) = \E_{h \sim \mu}[D_\alpha(p(\cdot \mid h) \,\|\, q_i(\cdot \mid o_i)\,r_{-i}(\cdot \mid h))]$ satisfies Equation~\eqref{eq:general-ref}:
\[
  q_i^\star(a_i \mid o_i) \propto \rho_i(a_i \mid o_i)\left\{\E_{\nu_i}\!\left[e^{\alpha X(h, a_i, a_{-i})}\left(\frac{r_{-i}(a_{-i} \mid h)}{\rho_{-i}(a_{-i} \mid h)}\right)^{\!1-\alpha}\right]\right\}^{\!1/\alpha}.
\]
In particular, when $r_{-i} = \rho_{-i}$, Equation~\eqref{eq:closed-form} holds: $\log q_i^\star(a_i \mid o_i) = \log \rho_i(a_i \mid o_i) + M_\alpha^{\nu_i}[X(h, a_i, a_{-i})] + \mathrm{const}(o_i)$. Moreover, the continuous limits $\alpha = 1$ and $\alpha \to 0$ coincide with direct minimization of expected forward KL and expected reverse KL, respectively.
\end{theorem}

\begin{proof}
We verify the general case $\alpha \in (0, \infty) \setminus \{1\}$ first, and then confirm both KL endpoints directly.

\medskip\noindent\textbf{Case 1: General $\alpha \in (0, \infty) \setminus \{1\}$.}
\begin{enumerate}
  \item Substitute the definition of $D_\alpha(p \,\|\, q_i r_{-i})$, expand $\E_{h \sim \mu}$ as $\sum_h \mu(h)$, and split $\sum_a = \sum_{a_i}\sum_{a_{-i}}$:
  \begin{align*}
    \mathcal{L}_\alpha(q_i) = \frac{1}{\alpha(1-\alpha)}\Bigg(1 - \sum_h \mu(h) \sum_{a_i}\sum_{a_{-i}} &p(a_i, a_{-i} \mid h)^\alpha \\
    &\times \big[q_i(a_i \mid \omega_i(h))\,r_{-i}(a_{-i} \mid h)\big]^{1-\alpha}\Bigg).
  \end{align*}
  \item Group histories $h$ according to the observation $o_i = \omega_i(h)$ using $\mu(h) = P_\mu(o_i)\,\mu(h \mid o_i)$, and pull $q_i(a_i \mid o_i)^{1-\alpha}$ outside the inner sums over $h \mid o_i$ and $a_{-i}$:
  \[
    \mathcal{L}_\alpha(q_i) = \sum_{o_i} P_\mu(o_i)\,\frac{1 - \sum_{a_i} q_i(a_i \mid o_i)^{1-\alpha}\,T(o_i, a_i)}{\alpha(1-\alpha)},
  \]
  where
  \[
    T(o_i, a_i) \triangleq \sum_{h} \mu(h \mid o_i)\sum_{a_{-i}} p(a_i, a_{-i} \mid h)^\alpha\,r_{-i}(a_{-i} \mid h)^{1-\alpha} > 0.
  \]
  \item Different observations $o_i$ decouple completely. Applying Lemma~\ref{lem:template-b} independently at each $o_i$ with $P_\mu(o_i) > 0$ gives the unique minimizer $q_i^\star(a_i \mid o_i) \propto T(o_i, a_i)^{1/\alpha}$.
  \item Substitute $p(a \mid h) = \rho_i(a_i \mid o_i)\,\rho_{-i}(a_{-i} \mid h)\,e^{X(h, a_i, a_{-i})}$ into $p(a \mid h)^\alpha$:
  \[
    p(a_i, a_{-i} \mid h)^\alpha = \rho_i(a_i \mid o_i)^\alpha\,\rho_{-i}(a_{-i} \mid h)^\alpha\,e^{\alpha X(h, a_i, a_{-i})}.
  \]
  \item Split $\rho_{-i}^\alpha\,r_{-i}^{1-\alpha} = \rho_{-i}\cdot\rho_{-i}^{\alpha - 1}\,r_{-i}^{1-\alpha} = \rho_{-i}\,(r_{-i}/\rho_{-i})^{1-\alpha}$ so that one factor of $\rho_{-i}$ combines with $\mu(h \mid o_i)$ to form $\nu_i(h, a_{-i} \mid o_i)$, and pull $\rho_i(a_i \mid o_i)^\alpha$ outside the sums:
  \begin{align*}
    T(o_i, a_i) = \rho_i(a_i \mid o_i)^\alpha \sum_h \mu(h \mid o_i)\sum_{a_{-i}} &\rho_{-i}(a_{-i} \mid h)\,e^{\alpha X(h, a_i, a_{-i})} \\
    &\times \left(\frac{r_{-i}(a_{-i} \mid h)}{\rho_{-i}(a_{-i} \mid h)}\right)^{\!1-\alpha}.
  \end{align*}
  \item Raising $T(o_i, a_i)$ to power $1/\alpha$ gives $(\rho_i^\alpha)^{1/\alpha} = \rho_i$ and yields Equation~\eqref{eq:general-ref}:
  \[
    q_i^\star(a_i \mid o_i) \propto \rho_i(a_i \mid o_i)\left\{\E_{\nu_i}\!\left[e^{\alpha X(h, a_i, a_{-i})}\left(\frac{r_{-i}(a_{-i} \mid h)}{\rho_{-i}(a_{-i} \mid h)}\right)^{\!1-\alpha}\right]\right\}^{\!1/\alpha}.
  \]
  \item Setting $r_{-i} = \rho_{-i}$ makes $(r_{-i}/\rho_{-i})^{1-\alpha} = 1$, and writing $u^{1/\alpha} = \exp(\frac{1}{\alpha}\log u)$ recovers Equation~\eqref{eq:closed-form}: $q_i^\star(a_i \mid o_i) \propto \rho_i(a_i \mid o_i)\exp(M_\alpha^{\nu_i}[X])$.
\end{enumerate}

\medskip\noindent\textbf{Case 2: Direct verification of endpoints $\alpha = 1$ and $\alpha \to 0$.}
\begin{enumerate}
  \item \textbf{Forward KL ($\alpha = 1$).} Expanding $\log\frac{p}{q_i r_{-i}} = \log p - \log q_i - \log r_{-i}$ leaves only $-\log q_i(a_i \mid o_i)$ dependent on $q_i$:
  \[
    \E_\mu\,\KL(p \,\|\, q_i r_{-i}) = \mathrm{const} - \sum_{o_i} P_\mu(o_i)\sum_{a_i}\underbrace{\left[\sum_h \mu(h \mid o_i)\sum_{a_{-i}} p(a_i, a_{-i} \mid h)\right]}_{=\,\E_{h \mid o_i}[p_i(a_i \mid h)]}\log q_i(a_i \mid o_i).
  \]
  By Gibbs' inequality (Lemma~\ref{lem:template-a}), the unique minimizer is $q_i^\star(a_i \mid o_i) = \E_{h \mid o_i}[p_i(a_i \mid h)]$, which matches Equation~\eqref{eq:general-ref} at $\alpha = 1$.
  \item \textbf{Reverse KL ($\alpha \to 0$).} Expanding $\E_\mu\,\KL(q_i r_{-i} \,\|\, p)$ and pulling $q_i(a_i \mid o_i)$ outside $\sum_{h \mid o_i}\sum_{a_{-i}} r_{-i}(a_{-i} \mid h)$ gives
  \begin{align*}
    \E_\mu\,\KL(q_i r_{-i} \,\|\, p)
      &= \sum_{o_i} P_\mu(o_i)\sum_{a_i} q_i(a_i \mid o_i)\Big[\log q_i(a_i \mid o_i) \\
      &\qquad - \E_{h \mid o_i}\,\E_{r_{-i}(\cdot \mid h)}[\log p(a_i, a_{-i} \mid h)]\Big] + \mathrm{const}.
  \end{align*}
  Since $\log p(a \mid h) = \log\rho_i(a_i \mid o_i) + \log\rho_{-i}(a_{-i} \mid h) + A(h, a)/\eta - \log Z(h)$ and both $\log\rho_{-i}$ and $\log Z(h)$ are independent of $a_i$, Lemma~\ref{lem:template-a} yields
  \begin{equation}
  \label{eq:app-revkl}
    q_i^\star(a_i \mid o_i) \propto \rho_i(a_i \mid o_i)\,\exp\!\Big\{\E_{h \sim \mu(\cdot \mid o_i)}\,\E_{a_{-i} \sim r_{-i}(\cdot \mid h)}\!\big[A(h, a_i, a_{-i})/\eta\big]\Big\},
  \end{equation}
  matching the $\alpha \to 0$ limit of Equation~\eqref{eq:general-ref} (as $\nu_i \cdot (r_{-i}/\rho_{-i}) = \mu(h \mid o_i)\,r_{-i}$).
\end{enumerate}
\end{proof}

\begin{remark}[Numerical verification of $q_1^\star(S)$ across $\alpha \in \{0, 1, \infty\}$]
In the $2 \times 2$ Stag Hunt ($\rho_1(S) = \rho_2(S) = 0.10$, $\eta = 1$, $r_2 = \rho_2$):
\begin{itemize}
  \item \textbf{$\alpha \to 0$:} Expected payoffs are $0.10(4) + 0.90(0) = 0.40$ for $S$ and $0.10(0) + 0.90(1) = 0.90$ for $H$. Unnormalized weights are $0.10\,e^{0.40} = 0.1491825$ and $0.90\,e^{0.90} = 2.2136428$, giving $q_1^\star(S) = 0.06314$ ($0.06$ in Figures~\ref{fig:overview-a} and~\ref{fig:archetypes}).
  \item \textbf{$\alpha = 1$:} Summing row $S$ of $p(a)$ from Appendix~\ref{app:joint} yields $q_1^\star(S) = p(S,S) + p(S,H) = 0.18648 + 0.03074 = 0.21722$ ($0.22$ in Figures~\ref{fig:overview-a} and~\ref{fig:archetypes}). The resulting product policy attains $q(S,S) = 0.21722^2 = 0.04719$ and expected return $0.04719(4) + 0.78278^2(1) = 0.80148$.
  \item \textbf{$\alpha \to \infty$:} Best-case payoffs are $\max(4, 0) = 4$ for $S$ and $\max(0, 1) = 1$ for $H$. Unnormalized weights are $0.10\,e^4 = 5.459815$ and $0.90\,e^1 = 2.446454$, yielding $q_1^\star(S) = 0.69057$ ($0.69$ in Figures~\ref{fig:overview-a} and~\ref{fig:archetypes}).
\end{itemize}
\end{remark}

\begin{remark}[Infinite history spaces]
On countably or uncountably infinite history spaces $\mathcal{H}$, full support alone does not guarantee finiteness of $T(o_i, a_i)$ (e.g., $\mu(k) = 2^{-k}$ with $r_2(0 \mid k) = 4^{-k}$ at $\alpha = 2$ produces $\sum_k 2^{-k}(4^{-k})^{-1} = \infty$). Theorem~\ref{thm:local-proj} extends verbatim to infinite spaces under the standard integrability assumption that $T(o_i, a_i) \in (0, \infty)$ for all $(o_i, a_i)$ and $\mathcal{L}_\alpha(q_i) < \infty$ for at least one candidate $q_i$.
\end{remark}

\subsection{Extension to Action-Conditioned Execution Graphs}
\label{app:thm1-dag}

Consider a directed acyclic execution graph (DAG) $G$ on $\{1, \dots, n\}$ where each agent $k$ conditions on $u_k = (o_k, a_{\pa(k)})$, yielding team policies $q(a \mid h) = \prod_{k=1}^n q_k(a_k \mid u_k)$. Holding all teammates $k \neq i$ at reference factors $r_k(a_k \mid u_k)$, observe that if $k$ is a \emph{descendant} of $i$ in $G$, then $u_k$ contains $a_i$ (directly or transitively), so $r_k(a_k \mid u_k)$ depends on agent $i$'s action $a_i$. Nevertheless, Equation~\eqref{eq:general-ref} extends unchanged with $o_i$ replaced by $u_i$.

\begin{theorem}[DAG Policy Projection]
\label{thm:dag-proj}
Let $G$ be a DAG on $\{1, \dots, n\}$ and let $\nu_i(h, a_{-i} \mid u_i, a_i)$ denote the conditional distribution of $(h, a_{-i})$ given $(u_i, a_i)$ under $\tilde{\nu}(h, a) = \mu(h)\prod_{k=1}^n \rho_k(a_k \mid u_k)$. Then the unique minimizer of $\E_{h \sim \mu}[D_\alpha(p(\cdot \mid h) \,\|\, q_i(\cdot \mid u_i)\prod_{k \neq i} r_k(\cdot \mid u_k))]$ satisfies
\[
  q_i^\star(a_i \mid u_i) \propto \rho_i(a_i \mid u_i)\left\{\E_{\nu_i(\cdot \mid u_i, a_i)}\!\left[e^{\alpha X(h, a)}\prod_{k \neq i}\left(\frac{r_k(a_k \mid u_k)}{\rho_k(a_k \mid u_k)}\right)^{\!1-\alpha}\right]\right\}^{\!1/\alpha}.
\]
Moreover, if $p$ lies in the DAG policy class $p(a \mid h) = \prod_{k=1}^n p_k(a_k \mid u_k)$, updating agents in reverse topological order recovers $q_i^\star = p_i$ in a single pass for every $\alpha > 0$.
\end{theorem}
\begin{proof}
\begin{enumerate}
  \item Grouping $\sum_h \mu(h)\sum_a p(a \mid h)^\alpha \big(q_i(a_i \mid u_i)\prod_{k \neq i} r_k(a_k \mid u_k)\big)^{1-\alpha}$ by agent $i$'s context $u_i = (o_i, a_{\pa(i)})$ and candidate action $a_i$ separates the objective into independent simplex problems across $u_i$, with
  \[
    T(u_i, a_i) = \sum_{h:\,\omega_i(h)=o_i} \mu(h \mid o_i)\sum_{a_{-i}:\,a_{\pa(i)}\text{ fixed}} p(a \mid h)^\alpha \prod_{k \neq i} r_k(a_k \mid u_k)^{1-\alpha}.
  \]
  \item Under $\tilde{\nu}(h, a) = \mu(h)\prod_{k=1}^n \rho_k(a_k \mid u_k)$, we check that the marginal normalizer $P_{\tilde{\nu}}(u_i \mid a_i)$ is independent of $a_i$. Because $G$ is acyclic, no descendant $d \in \mathrm{desc}(i)$ is an ancestor of $\pa(i)$, so $u_i = (o_i, a_{\pa(i)})$ never constrains $a_{\mathrm{desc}(i)}$. Summing out descendants in \emph{reverse topological order} (starting from sinks) yields
  \[
    \sum_{a_{\mathrm{desc}(i)}} \prod_{d \in \mathrm{desc}(i)} \rho_d(a_d \mid o_d, a_{\pa(d)}) = 1 \qquad \text{for every } h \text{ and every } a_i.
  \]
  Hence $P_{\tilde{\nu}}(u_i, a_i) = P_{\tilde{\nu}}(u_i)\,\rho_i(a_i \mid u_i)$, so the conditional measure $\nu_i(h, a_{-i} \mid u_i, a_i)$ has an $a_i$-free denominator $P_{\tilde{\nu}}(u_i)$.
  \item Substituting $p = \rho\,e^X$, factoring $\rho_k^\alpha r_k^{1-\alpha} = \rho_k (r_k/\rho_k)^{1-\alpha}$, and applying Lemma~\ref{lem:template-b} produces the stated closed form (with parents' actions $a_{\pa(i)}$ serving as Bayesian evidence on $h$ and descendants responding to $a_i$ under $\rho_{\mathrm{desc}(i)}$).
  \item Finally, if $p(a \mid h) = \prod_{k=1}^n p_k(a_k \mid u_k)$ and we update in reverse topological order, all descendants $d \in \mathrm{desc}(i)$ already satisfy $r_d = p_d$, so $p_d^\alpha r_d^{1-\alpha} = p_d$ sums to $1$ in reverse topological order. Every factor $p_k^\alpha r_k^{1-\alpha}$ for non-descendants $k \notin \{i\} \cup \mathrm{desc}(i)$ is independent of $a_i$ and cancels upon normalizing $T(u_i, a_i)^{1/\alpha}$, leaving $q_i^\star(a_i \mid u_i) \propto (p_i(a_i \mid u_i)^\alpha)^{1/\alpha} = p_i(a_i \mid u_i)$ for every $\alpha > 0$.
\end{enumerate}
\end{proof}

\paragraph{Connection to MAT, AR-MAPPO, and ACE.}
Taking $G$ to be a complete chain $u_i = (h, a_{1:i-1})$ makes the product $\prod_{i=1}^n q_i(a_i \mid h, a_{1:i-1})$ expressive enough to represent any joint target $p(a \mid h)$ exactly. Setting $\alpha \to 0$ on this class yields the unclipped first-order objective of MAT \citep{mat} (and, with local observations $u_i = (o_i, a_{1:i-1})$, of AR-MAPPO \citep{armappo}). Conversely, taking $\alpha \to \infty$ over undecided followers $a_{i+1:n}$ evaluates each partial prefix $(h, a_{1:i})$ by $\max_{a_{i+1:n}} Q(h, a_{1:i}, a_{i+1:n})$, recovering the sequential max-backup structure of ACE \citep{ace}.

\section{Method-by-Method Derivations for the Unification Table}
\label{app:methods}

We now verify line by line how substituting the choices in Table~\ref{tab:methods} into Equations~\eqref{eq:closed-form} and~\eqref{eq:general-ref} recovers each family of cooperative MARL methods.

\subsection{Simultaneous Policy Gradients: Independent NPG, IPPO/MAPPO, COMA, Decentralized Critics, FACMAC, and MADDPG}
\label{app:sim}

\paragraph{Independent Natural Policy Gradient (exact update).}
Consider a one-state cooperative game with reward $R(a)$ and entropy regularization $\tau \ge 0$, so $A(a) = R(a) - \tau\log\rho(a)$. Parameterize $\rho_i(b) = e^{\theta_{i,b}} / \sum_{b'} e^{\theta_{i,b'}}$ by tabular softmax logits $\theta_{i,b}$, and take $\alpha \to 0$ with $r_{-i} = \rho_{-i}$ in Equation~\eqref{eq:app-revkl}:
\begin{enumerate}
  \item Substitute $\log\rho(b, a_{-i}) = \log\rho_i(b) + \log\rho_{-i}(a_{-i})$ and average over $a_{-i} \sim \rho_{-i}$:
  \[
    \E_{\rho_{-i}}\!\big[A(b, a_{-i})\big] = \bar{R}_i(b) - \tau\log\rho_i(b) - \tau\,\E_{\rho_{-i}}[\log\rho_{-i}(a_{-i})],
  \]
  where $\bar{R}_i(b) = \E_{\rho_{-i}}[R(b, a_{-i})]$ and the last term is independent of $b$.
  \item Insert into $\log q_i^\star(b) = \log\rho_i(b) + \frac{1}{\eta}\E_{\rho_{-i}}[A(b, a_{-i})] + \mathrm{const}$ and expand $\log\rho_i(b) = \theta_{i,b} - \log Z_i$:
  \[
    \log q_i^\star(b) = \left(1 - \frac{\tau}{\eta}\right)\theta_{i,b} + \frac{1}{\eta}\bar{R}_i(b) + \mathrm{const}.
  \]
  \item For softmax policies, the Fisher matrix is $F_i(\theta_i) = \mathrm{diag}(\rho_i) - \rho_i\rho_i^\top$ and $\nabla_{\theta_{i,b}} J_\tau(\rho) = \rho_i(b)[\bar{R}_i(b) - \tau\log\rho_i(b) - V_\tau]$, so Kakade's natural-gradient identity \citep{kakade, npg} gives $F_i(\theta_i)^\dagger \nabla_{\theta_i} J_\tau(\rho) = \bar{R}_i - \tau\theta_i + \mathrm{const}$. Hence
  \[
    \theta_{i,b}^{\mathrm{new}} = \theta_{i,b} + \frac{1}{\eta}\big(\bar{R}_i(b) - \tau\theta_{i,b}\big) = \theta_i + \frac{1}{\eta}\,F_i(\theta_i)^\dagger \nabla_{\theta_i} J_\tau(\rho),
  \]
  matching one exact step of independent NPG with step size $1/\eta$.
\end{enumerate}

\paragraph{IPPO, MAPPO, COMA, and first-order $\alpha$-invariance.}
At $\alpha \to 0$ with $r_{-i} = \rho_{-i}$, rewriting the reverse-KL projection objective via importance sampling gives
\[
  -\eta\,\E_\mu\KL(q_i\rho_{-i} \,\|\, p) = \E_{h \sim \mu,\, a \sim \rho}\!\left[\frac{q_i(a_i \mid o_i)}{\rho_i(a_i \mid o_i)}\,A^\rho(h, a)\right] - \eta\,\E_\mu\KL(q_i \,\|\, \rho_i) + \mathrm{const}.
\]
The first term is identically the unclipped surrogate objective of IPPO \citep{ippo} and MAPPO \citep{mappo}, and its gradient with respect to $q_i$'s parameters evaluated at $q_i = \rho_i$ is the exact per-agent policy gradient (as the KL penalty has zero first derivative at $q_i = \rho_i$). In COMA \citep{coma}, the counterfactual baseline $b_i(h, a_{-i}) = \sum_{a_i'} \rho_i(a_i' \mid o_i)\,Q(h, a_i', a_{-i})$ does not depend on $a_i$, so $\E_{a_i \sim \rho_i}[\nabla\log\rho_i(a_i \mid o_i)\,b_i(h, a_{-i})] = 0$ and the conditional mean $\E_{\nu_i}[A_i^\rho]$ equals $\E_{\nu_i}[A^\rho]$ up to an $a_i$-free shift. Furthermore, by Equation~\eqref{eq:app-var-exp} applied to $Y = \lambda A$ with $\lambda = 1/\eta$,
\[
  M_\alpha^{\nu_i}[\lambda A] = \lambda\E_{\nu_i}[A] + \frac{\alpha\lambda^2}{2}\Var_{\nu_i}(A) + O(\lambda^3),
\]
showing that $\alpha$ enters only at $O(\lambda^2)$: every finite $\alpha$ shares the exact same infinitesimal policy gradient at $q_i = \rho_i$.

\paragraph{Decentralized critics, FACMAC, and MADDPG.}
In \citet{lyu}, a decentralized critic trained by on-policy squared TD error converges at its population fixed point to $Q_{\mathrm{dec}}^\rho(o_i, a_i) = \E_{\nu_i}[Q^\rho(h, a_i, a_{-i})]$, which is directly the $\alpha \to 0$ aggregated score. For continuous actions with Gaussian actor $q_i(\cdot \mid o_i) = \mathcal{N}(\mu_{\theta_i}(o_i), \sigma^2 I)$ centered around $\rho_i = \mathcal{N}(\bar{\mu}_i(o_i), \sigma^2 I)$, differentiating the $\alpha \to 0$ objective $\E_{\mu, r_{-i}, a_i \sim q_i}[Q(h, a_i, a_{-i})]$ with respect to $\theta_i$ via the reparameterization $a_i = \mu_{\theta_i}(o_i) + \sigma \epsilon$ and taking the zero-noise limit $\sigma \to 0$ yields the deterministic policy gradient
\[
  \E_{h \sim \mu,\, a_{-i} \sim r_{-i}(\cdot \mid h)}\!\Big[\nabla_{a_i} Q(h, a_i, a_{-i})\big|_{a_i = \mu_{\theta_i}(o_i)}\,\nabla_{\theta_i}\mu_{\theta_i}(o_i)\Big].
\]
Setting $r_{-i} = \rho_{-i}$ with a factored critic $Q_{\mathrm{tot}}$ recovers the policy gradient of FACMAC \citep{facmac}, while setting $r_{-i}$ to the replay-buffer teammate action distribution with a centralized critic $Q$ recovers MADDPG \citep{maddpg}.

\subsection{Sequential Policy Optimization: HATRPO, HAPPO, HASAC, HAML/MEHAML, and A2PO}
\label{app:seq}

Order the agents $1, \dots, n$. When agent $i$ updates, predecessors $j < i$ have moved to $q_j$ while successors $k > i$ remain at $\rho_k$, so $r_{-i}(a_{-i} \mid h) = \big(\prod_{j < i} q_j(a_j \mid o_j)\big)\big(\prod_{k > i} \rho_k(a_k \mid o_k)\big)$.

\begin{enumerate}
  \item \textbf{HATRPO and HAPPO \citep{hatrpo}.} Changing measure from $r_{-i}$ back to $\rho_{-i}$ inside the $\alpha \to 0$ objective of Equation~\eqref{eq:alpha-obj} yields
  \begin{align*}
    -\eta\,\E_\mu\KL(q_i r_{-i} \,\|\, p)\big|_{q_i\text{-terms}}
      &= \E_{h, a \sim \mu\rho}\!\left[\frac{q_i(a_i \mid o_i)}{\rho_i(a_i \mid o_i)}\underbrace{\left(\prod_{j < i}\frac{q_j(a_j \mid o_j)}{\rho_j(a_j \mid o_j)}\right)}_{=\,M^{1:i-1}(h, a)} A^\rho(h, a)\right] \\
      &\quad - \eta\,\E_\mu\KL(q_i \,\|\, \rho_i).
  \end{align*}
  The multiplier $M^{1:i-1}$ is verbatim the sequential importance ratio of HATRPO and HAPPO (before ratio clipping), and Equation~\eqref{eq:app-revkl} is the exact tabular softmax trust-region step of HATRPO.
  \item \textbf{HASAC \citep{hasac}.} Set full state observation $o_i = s$, entropy-augmented score $A(s, a) = Q(s, a) - \tau\log\rho(a \mid s)$, and $\eta = \tau > 0$ in Equation~\eqref{eq:app-revkl}:
  \begin{align*}
    \log q_i^\star(a_i \mid s)
      &= \log\rho_i(a_i \mid s) + \frac{1}{\tau}\E_{r_{-i}}\!\Big[Q(s, a_i, a_{-i}) - \tau\log\rho_i(a_i \mid s) - \tau\log\rho_{-i}(a_{-i} \mid s)\Big] + \mathrm{const}(s) \\
      &= \cancel{\log\rho_i(a_i \mid s)} - \cancel{\log\rho_i(a_i \mid s)} + \frac{1}{\tau}\E_{r_{-i}(\cdot \mid s)}\!\big[Q(s, a_i, a_{-i})\big] + \mathrm{const}(s).
  \end{align*}
  The prior $\log\rho_i$ cancels identically, and $-\E_{r_{-i}}[\log\rho_{-i}]$ is independent of $a_i$, yielding HASAC's exact Boltzmann target $q_i^\star(a_i \mid s) \propto \exp(\E_{r_{-i}}[Q(s, a_i, a_{-i})]/\tau)$.
  \item \textbf{HAML, MEHAML, and A2PO.} Choosing the drift functional $\mathfrak{D}_i(q_i \,\|\, \rho_i) = \eta\,\KL(q_i \,\|\, \rho_i)$ makes the sequential $\alpha \to 0$ projection an exact instance of Heterogeneous-Agent Mirror Learning \citep{haml} and its maximum-entropy extension MEHAML \citep{hasac}. A2PO \citep{a2po} shares the same sequential reference $r_j = q_j$ ($j < i$) while re-estimating advantages using partially updated predecessor actions.
\end{enumerate}

\begin{remark}[Numerical verification of HATRPO vs.\ HASAC on the $2 \times 2$ Stag Hunt]
\textbf{HATRPO ($\tau = 0$, $\eta = 1$):} Agent~1 updates first from $0.10$ to $q_1(S) = 0.06314$ (Appendix~\ref{app:thm1}). Agent~2 then evaluates $S$ and $H$ against $r_1(S) = 0.06314$, giving $\E_{r_1}[R(S, a_1)] = 0.25255$ and $\E_{r_1}[R(H, a_1)] = 0.93686$, hence $q_2^\star(S) = \frac{0.10\,e^{0.25255}}{0.10\,e^{0.25255} + 0.90\,e^{0.93686}} = 0.05307$ ($0.05$ in Figure~\ref{fig:archetypes}, Panel~2).
\textbf{HASAC ($\tau = 1$, $\eta = 1$, $Q = R$):} Because $\rho_i$ cancels, Agent~1 moves to $q_1^\star(S) = \frac{e^{0.40}}{e^{0.40} + e^{0.90}} = 0.37754$; installing $r_1(S) = 0.37754$ gives Agent~2 $\E_{r_1}[R(S, a_1)] = 1.51016$ vs.\ $\E_{r_1}[R(H, a_1)] = 0.62246$, yielding $q_2^\star(S) = \frac{1}{1 + e^{0.62246 - 1.51016}} = 0.70842$.
\end{remark}

\subsection{Value Decomposition: FOP/OMIGA, VDN, QMIX, QPLEX, and QTRAN}
\label{app:vd}

\subsubsection{Additive Decomposition and Order/Schedule Invariance}
\label{app:prop1}

\begin{proposition}[Order and Schedule Invariance under Additive Scores]
\label{prop:additive-inv}
Suppose the score decomposes additively as $A(h, a) = v_i(o_i, a_i) + B_i(h, a_{-i})$ (for instance, $A(h, a) = \sum_{k=1}^n v_k(o_k, a_k) - V(h)$). Then for every divergence order $\alpha \in [0, \infty]$ and every positive action-independent reference $r_{-i}(a_{-i} \mid h) > 0$, Equation~\eqref{eq:general-ref} yields the identical local update
\[
  q_i^\star(a_i \mid o_i) \propto \rho_i(a_i \mid o_i)\,\exp\!\left(\frac{v_i(o_i, a_i)}{\eta}\right).
\]
\end{proposition}
\begin{proof}
\begin{enumerate}
  \item Write $X(h, a_i, a_{-i}) = \frac{v_i(o_i, a_i)}{\eta} + \tilde{B}_i(h, a_{-i})$, where $\tilde{B}_i(h, a_{-i}) \triangleq \frac{B_i(h, a_{-i})}{\eta} - \log Z(h)$ does not depend on $a_i$.
  \item Factor $e^{\alpha X(h, a_i, a_{-i})} = \exp(\alpha v_i(o_i, a_i)/\eta)\,e^{\alpha \tilde{B}_i(h, a_{-i})}$. Since $(o_i, a_i)$ is fixed inside $\E_{\nu_i}$, pulling $\exp(\alpha v_i/\eta)$ outside the expectation and raising to power $1/\alpha$ gives
  \begin{align*}
    \left\{\E_{\nu_i}\!\left[e^{\alpha X}\left(\frac{r_{-i}}{\rho_{-i}}\right)^{\!1-\alpha}\right]\right\}^{\!1/\alpha}
      &= \exp\!\left(\frac{v_i(o_i, a_i)}{\eta}\right) \\
      &\quad \times \underbrace{\left\{\E_{\nu_i}\!\left[e^{\alpha \tilde{B}_i(h, a_{-i})}\left(\frac{r_{-i}}{\rho_{-i}}\right)^{\!1-\alpha}\right]\right\}^{\!1/\alpha}}_{\triangleq\,C_i(o_i) > 0}.
  \end{align*}
  \item Because neither $\nu_i$, $r_{-i}$, nor $\tilde{B}_i$ depends on $a_i$, $C_i(o_i)$ is identical for all $a_i \in \mathcal{A}_i$ and cancels upon normalization:
  \[
    q_i^\star(a_i \mid o_i) = \frac{\rho_i(a_i \mid o_i)\,e^{v_i(o_i, a_i)/\eta}\,\cancel{C_i(o_i)}}{\sum_{a_i'} \rho_i(a_i' \mid o_i)\,e^{v_i(o_i, a_i')/\eta}\,\cancel{C_i(o_i)}} \propto \rho_i(a_i \mid o_i)\,e^{v_i(o_i, a_i)/\eta}.
  \]
\end{enumerate}
\end{proof}

Setting uniform $\rho_i$ with $\eta > 0$ yields the exact factored maximum-entropy Boltzmann policy $q_i^\star(a_i \mid o_i) \propto \exp(v_i(o_i, a_i)/\eta)$ of FOP \citep{fop} and OMIGA \citep{omiga}. Taking the greedy limit $\eta \downarrow 0$ when $v_i(o_i, \cdot)$ has a unique maximizer $a_i^\star$ concentrates $q_i^\star(a_i^\star \mid o_i) \to 1$, recovering VDN's decentralized greedy selection \citep{vdn}.

\subsubsection{Monotonic and Duplex Mixing: QMIX, QPLEX, and QTRAN}
\label{app:qmix}

In QMIX \citep{qmix}, $Q_{\mathrm{tot}}(h, a) = f_h(Q_1(o_1, a_1), \dots, Q_n(o_n, a_n))$ is monotonically non-decreasing in each utility. Suppose $Q_i(o_i, \cdot)$ has a unique maximizer $a_i^\star$ and $f_h$ satisfies \emph{strict} monotonicity with margin $\delta > 0$: $f_h(Q_i(o_i, a_i^\star), Q_{-i}) \ge f_h(Q_i(o_i, b), Q_{-i}) + \delta$ for every $b \neq a_i^\star$ and every $(h, a_{-i})$ compatible with $o_i$. Then $X(h, a_i^\star, a_{-i}) - X(h, b, a_{-i}) \ge \delta / \eta$ pointwise. By monotonicity and shift equivariance of $M_\alpha$ (Appendix~\ref{app:tk-emean}), for every $\alpha \in [0, \infty]$ and positive $r_{-i}$,
\[
  \log\frac{q_i^\star(a_i^\star \mid o_i)}{q_i^\star(b \mid o_i)} \ge \log\frac{\rho_i(a_i^\star \mid o_i)}{\rho_i(b \mid o_i)} + \frac{\delta}{\eta} \;\xrightarrow{\eta \downarrow 0}\; +\infty \quad\Longrightarrow\quad q_i^\star(a_i^\star \mid o_i) \to 1.
\]
Under weak monotonicity ($\partial f_h / \partial Q_i \ge 0$), if $\partial f_h / \partial Q_i = 0$ on most configurations except a rare cooperative action, $\alpha \to 0$ can tie at finite $\eta$. In QPLEX \citep{qplex}, duplex dueling constrains $Q_{\mathrm{tot}}(h, a) = \sum_k V_k(o_k) + \sum_k \lambda_k(h, a)\,A_k(o_k, a_k)$ with $\lambda_k(h, a) > 0$ and $A_k(o_k, a_k) \le 0$ vanishing at $a_k^\star$, so $a^\star = (a_1^\star, \dots, a_n^\star)$ is the unique joint maximizer of $Q_{\mathrm{tot}}$; consequently, for any fixed $\alpha > 0$ and $r_{-i} = \rho_{-i} > 0$, $\beta = \alpha/\eta \to \infty$ as $\eta \downarrow 0$ concentrates $M_\alpha^{\nu_i}[X]$ on the joint maximum and recovers $q_i^\star(a_i^\star \mid o_i) \to 1$. QTRAN \citep{qtran} pursues the same greedy-consistency target via affine value constraints without restricting $Q_{\mathrm{tot}}$ to monotonic mixers.

\subsection{Action-Conditioned and Teacher-Guided Methods: BPTA, MAGPO, A2D, AgentMixer, and PTDE}
\label{app:dag}

\paragraph{BPTA: DAG projection, descendant KL drift, and score vs.\ pathwise gradient.}
Backpropagation Through Agents (BPTA; \citealp{bpta}) executes on a DAG $q(a \mid s) = \prod_{i=1}^n q_i(a_i \mid s, a_{\pa(i)})$ and updates in reverse topological order $n, \dots, 1$. Comparing BPTA with Theorem~\ref{thm:dag-proj} at $\alpha \to 0$ clarifies two structural points:
\begin{enumerate}
  \item \textbf{Descendant reaction KL term.} Holding predecessors at $\rho_j$ and already-updated descendants $d \in \mathrm{desc}(i)$ at $r_d = q_d$, expanding $-\eta\,\KL(q_i r_{-i} \,\|\, p)$ gives
  \begin{align*}
    -\eta\,\KL(q_i r_{-i} \,\|\, p)
      &= \E_{a_i \sim q_i,\, a_{\mathrm{desc}} \sim q_{\mathrm{desc}}}\!\big[A^\rho(s, a)\big] - \eta\,\KL(q_i \,\|\, \rho_i) \\
      &\quad - \eta \sum_{d \in \mathrm{desc}(i)} \E_{q_i q_{\mathrm{desc}}}\!\Big[\KL\big(q_d(\cdot \mid s, a_{\pa(d)}) \,\big\|\, \rho_d(\cdot \mid s, a_{\pa(d)})\big)\Big] + \mathrm{const}.
  \end{align*}
  Rewriting the first term via the successor importance ratio $M^{i+1:n} = \prod_{d > i} q_d / \rho_d$ matches BPTA's direct surrogate objective; the final term is an $a_i$-dependent descendant trust-region cost of order $O(\|q_d - \rho_d\|^2)$ omitted by BPPO.
  \item \textbf{Score vs.\ reparameterized follower term.} Let agent~1 sample $a_1 \sim \pi_{\theta_1}(a_1)$ (reparameterizable as $a_1 = g_{\theta_1}(\epsilon)$), agent~2 respond via $\pi_2(a_2 \mid a_1)$, and $J(\theta_1) = \iint \pi_{\theta_1}(a_1)\,\pi_2(a_2 \mid a_1)\,R(a_1, a_2)\,da_1\,da_2$. Because $\theta_1$ appears only in $\pi_{\theta_1}(a_1)$ inside the dummy integral, differentiating directly gives
  \[
    \frac{dJ}{d\theta_1} = \iint \big[\nabla_{\theta_1}\log\pi_{\theta_1}(a_1)\big]\,\pi_{\theta_1}(a_1)\,\pi_2(a_2 \mid a_1)\,R(a_1, a_2)\,da_1\,da_2,
  \]
  meaning the score-function term alone already accounts for agent~2's response. To see this explicitly, take $a_1 \sim \mathcal{N}(\theta_1, 1)$, $a_2 \mid a_1 \sim \mathcal{N}(a_1, 1)$ (so $a_2 = a_1 + \xi_2$ with $\xi_2 \sim \mathcal{N}(0, 1)$), and $R(a_1, a_2) = a_2$. Then $J(\theta_1) = \E[a_2] = \theta_1$ has exact derivative $\frac{dJ}{d\theta_1} = 1$. The score-function term yields $\E[(a_1 - \theta_1)a_2] = \Var(a_1) = 1$, whereas adding an extra pathwise follower term $\E[(\nabla_{a_1}\log\pi_2(a_2 \mid a_1))\frac{\partial g_{\theta_1}}{\partial \theta_1} R] = \E[(a_2 - a_1)\cdot 1 \cdot a_2] = \Var(\xi_2) = 1$ sums to $2$, double-counting the follower reaction.
\end{enumerate}

\paragraph{Teacher-guided distillation: MAGPO, A2D, AgentMixer, and PTDE.}
Given a centralized teacher $p(\cdot \mid h)$, minimizing Equation~\eqref{eq:alpha-obj} at $\alpha \to 0$ with $r_{-i} = \rho_{-i}$ recovers MAGPO's decentralized learner projection objective $\E_\mu\,\KL(q_i \rho_{-i} \,\|\, p)$ \citep{magpo}. Setting $\alpha = 1$ yields A2D's conditional marginal student $q_i^\star(a_i \mid o_i) = \E_{h \mid o_i}[p_i(a_i \mid h)]$ \citep{a2d}. AgentMixer \citep{agentmixer} and PTDE \citep{ptde} share the same centralized-teacher-to-decentralized-student projection structure while introducing mode-consistency or personalized-distillation constraints to mitigate mode averaging when $p$ is multimodal.

\subsection{Optimistic and Risk-Seeking Methods: Risk-Seeking MARL, RS-CPI, Distributed Q, Hysteretic Q, and Lenient Q}
\label{app:opt}

\begin{itemize}
  \item \textbf{Risk-Seeking MARL \citep{zhang} and RS-CPI \citep{rscpi}.} Setting $u_i = h$, $\alpha = 1$, $A = Q$, and $\eta = 1/\beta$ in Equation~\eqref{eq:joint-target} produces the exact auxiliary joint distribution $p(a \mid h) \propto \rho(a \mid h)\,e^{\beta Q(h, a)}$ of \citet{zhang}. Its marginal $p_i(a_i \mid h) \propto \rho_i(a_i \mid h)\,\E_{\rho_{-i}}[e^{\beta Q(h, a_i, a_{-i})}]$ equals Equation~\eqref{eq:closed-form} at $\alpha = 1$, giving the exponential-mean score $\frac{1}{\beta}\log\E_{\rho_{-i}}[e^{\beta Q}]$ and identical fixed points $q_i^\star = \rho_i$. RS-CPI \citep{rscpi} applies the same exponential mean $M_\alpha^{\nu_i}$ jointly over unobserved histories and teammate actions under partial observability ($u_i = o_i$).
  \item \textbf{Distributed Q-learning \citep{lauer}.} In deterministic cooperative games with $u_i = h$ and $r_{-i} = \rho_{-i}$, updating $Q_i(h, a_i)$ only on improvements converges to $Q_i^\star(h, a_i) = \max_{a_{-i}} R(h, a_i, a_{-i}) = \eta\,M_\infty^{\nu_i}[X] + \eta\log Z(h)$ (Appendix~\ref{app:tk-emean}), and taking $\eta \downarrow 0$ selects the same greedy action.
  \item \textbf{Hysteretic and Lenient Q-learning \citep{hysteretic, lenient, lenientdeep}.} For random teammate returns $Y \sim \nu$, hysteretic updates use learning rate $\alpha_+$ when $Y - Q_i \ge 0$ and $\alpha_-$ when $Y - Q_i < 0$. Its stationary fixed point satisfies $\alpha_+\E_\nu[\max(Y - Q_i^\star, 0)] = \alpha_-\E_\nu[\max(Q_i^\star - Y, 0)]$ (the expectile of order $\frac{\alpha_+}{\alpha_+ + \alpha_-}$), coinciding with $M_0^\nu[Y] = \E_\nu[Y]$ when $\alpha_+ = \alpha_-$ and with $M_\infty^\nu[Y] = \max_{\nu(y)>0} y$ as $\alpha_-/\alpha_+ \to 0$. Likewise, lenient updates on the maximum of $k$ independent samples satisfy $\E[\max(Y_1, \dots, Y_k)] = \E_\nu[Y]$ at $k = 1$ and converge to $M_\infty^\nu[Y]$ as $k \to \infty$.
\end{itemize}
Optimistic MAPG \citep{optimappo} is analyzed directly in Appendix~\ref{app:thm2} alongside Theorem~\ref{thm:scaling}.

\section{Coordination Properties, Decompositions, and Scaling Laws}
\label{app:properties}

\subsection{Unique Schedule Invariance and Global Separation at \texorpdfstring{$\alpha = 1$}{alpha = 1}}
\label{app:cor1}

\begin{corollary}[Schedule Invariance and Global Factor Separation at $\alpha = 1$]
\label{cor:alpha1}
At $\alpha = 1$, minimizing $\E_{h \sim \mu}[\KL(p(\cdot \mid h) \,\|\, \prod_{i=1}^n q_i(\cdot \mid o_i))]$ jointly over all decentralized policies $(q_1, \dots, q_n)$ decouples across agents and attains its unique global minimum at $q_i^\star(a_i \mid o_i) = \E_{h \sim \mu(\cdot \mid o_i)}[p_i(a_i \mid h)]$ in a single parallel pass, identically to every sequential update ordering. Moreover, $\alpha = 1$ is the unique divergence order for which Equation~\eqref{eq:general-ref} is invariant to the teammate reference $r_{-i}$.
\end{corollary}
\begin{proof}
\begin{enumerate}
  \item Using $\log\prod_{i=1}^n q_i = \sum_{i=1}^n \log q_i$, expand the joint forward KL:
  \begin{align*}
    \E_{h \sim \mu}\,\KL\!\left(p(\cdot \mid h) \,\middle\|\, \prod_{i=1}^n q_i(\cdot \mid o_i)\right)
      &= \E_{h \sim \mu}\!\left[\sum_a p(a \mid h)\log p(a \mid h) - \sum_{i=1}^n \sum_a p(a \mid h)\log q_i(a_i \mid o_i)\right] \\
      &= -H_\mu(a \mid h) - \sum_{i=1}^n \sum_{o_i} P_\mu(o_i)\sum_{a_i}\Big(\E_{h \mid o_i}\big[p_i(a_i \mid h)\big]\Big)\log q_i(a_i \mid o_i),
  \end{align*}
  where we summed out $a_{-i}$ in the $i$-th term to form the marginal $p_i(a_i \mid h)$ and grouped histories by $o_i$.
  \item Agent $j$'s policy $q_j$ does not appear in agent $i$'s term. Applying Lemma~\ref{lem:template-a} independently to each $(i, o_i)$ gives the unique global product minimizer $q_i^\star(a_i \mid o_i) = \E_{h \mid o_i}[p_i(a_i \mid h)]$.
  \item Conversely, in Equation~\eqref{eq:general-ref}, the factor $(r_{-i}/\rho_{-i})^{1-\alpha}$ vanishes identically for all $r_{-i}$ if and only if $1 - \alpha = 0$, i.e., $\alpha = 1$. For any $\alpha \neq 1$, an interacting target such as $p = \bigl(\begin{smallmatrix}0.40 & 0.10 \\ 0.10 & 0.40\end{smallmatrix}\bigr)$ strictly shifts $q_1^\star$ when $r_2$ changes from $(0.8, 0.2)$ to $(0.2, 0.8)$.
\end{enumerate}
\end{proof}

\subsection{Exact Forward-KL Residual Decomposition}
\label{app:decomp}

\begin{proposition}[Information Cost of Decentralization]
\label{prop:kl-decomp}
For any centralized target $p(a \mid h)$ and visitation distribution $\mu(h)$, the minimum expected forward KL attainable by decentralized policies $q(a \mid h) = \prod_{i=1}^n q_i(a_i \mid o_i)$ satisfies Equation~\eqref{eq:kl-decomp}:
\[
  \min_{q_1,\dots,q_n} \E_{h \sim \mu}\!\left[\KL\!\left(p(\cdot \mid h) \,\middle\|\, \prod_{i=1}^n q_i(\cdot \mid o_i)\right)\right] = \E_{h \sim \mu}\!\big[\TC_p(a \mid h)\big] + \sum_{i=1}^n I_{\mu p}(a_i;\, h \mid o_i).
\]
Furthermore, extending agent $i$'s conditioning context from $u_i$ to $(u_i, a_k)$ along a DAG reduces this residual by $I_{\mu p}(a_i;\, a_k \mid u_i)$.
\end{proposition}
\begin{proof}
Substitute the global minimizer $q_i^\star(a_i \mid o_i) = P_{\mu p}(a_i \mid o_i) = \E_{h \mid o_i}[p_i(a_i \mid h)]$ from Corollary~\ref{cor:alpha1}.
\begin{enumerate}
  \item Multiply and divide inside the logarithm by $\prod_{i=1}^n p_i(a_i \mid h)$:
  \[
    \log\frac{p(a \mid h)}{\prod_{i=1}^n q_i^\star(a_i \mid o_i)} = \log\frac{p(a \mid h)}{\prod_{i=1}^n p_i(a_i \mid h)} + \sum_{i=1}^n \log\frac{p_i(a_i \mid h)}{q_i^\star(a_i \mid o_i)}.
  \]
  \item Taking $\E_{h \sim \mu}\,\E_{a \sim p(\cdot \mid h)}$ of the first term yields Watanabe's expected total correlation \citep{watanabe60}:
  \[
    \E_{h \sim \mu}\!\left[\KL\!\left(p(\cdot \mid h) \,\middle\|\, \prod_{i=1}^n p_i(\cdot \mid h)\right)\right] = \E_{h \sim \mu}\!\big[\TC_p(a \mid h)\big] \ge 0.
  \]
  \item In the $i$-th term of the second sum, summing out $a_{-i}$ and noting that $o_i = \omega_i(h)$ is a deterministic function of $h$ (so $P_{\mu p}(a_i \mid h, o_i) = p_i(a_i \mid h)$) gives the conditional mutual information:
  \[
    \sum_h \mu(h)\sum_{a_i} p_i(a_i \mid h)\log\frac{P_{\mu p}(a_i \mid h, o_i)}{P_{\mu p}(a_i \mid o_i)} = I_{\mu p}(a_i;\, h \mid o_i) \ge 0.
  \]
  Combining Steps~2 and~3 proves Equation~\eqref{eq:kl-decomp}.
  \item On a DAG with conditioning $u_i = (o_i, a_{\pa(i)})$ and topological predecessors $\pre(i)$, applying the chain rule $\log p(a \mid h) = \sum_{i=1}^n \log p(a_i \mid h, a_{\pre(i)})$ gives the residual
  \[
    \sum_{i=1}^n I_{\mu p}(a_i;\, h \mid u_i) + \sum_{i=1}^n I_{\mu p}\big(a_i;\, a_{\pre(i) \setminus \pa(i)} \,\big|\, h, a_{\pa(i)}\big).
  \]
  Adding an edge $k \to i$ replaces $q_i^\star(a_i \mid u_i) = P_{\mu p}(a_i \mid u_i)$ with $P_{\mu p}(a_i \mid u_i, a_k)$, reducing the expected KL by $\E_{\mu p}\!\big[\log\frac{P_{\mu p}(a_i \mid u_i, a_k)}{P_{\mu p}(a_i \mid u_i)}\big] = I_{\mu p}(a_i;\, a_k \mid u_i)$.
\end{enumerate}
\end{proof}

\subsection{Additive-Advantage Global Optimality and Single-Agent Matched-Step Bound}
\label{app:add}

Consider maximizing the KL-regularized product-policy objective $\mathcal{F}(q) = \E_{h \sim \mu, a \sim q}[A(h, a)] - \eta\sum_{i=1}^n \E_\mu\,\KL(q_i(\cdot \mid o_i) \,\|\, \rho_i(\cdot \mid o_i))$ over decentralized policies $q = \prod_{i=1}^n q_i$. When $A(h, a) = c(h) + \sum_{i=1}^n U_i(h, a_i)$ has no cross-agent interaction terms, summing out $a_{-i}$ in the $i$-th term yields $\E_{\mu q}[U_i(h, a_i)] = \sum_{o_i} P_\mu(o_i)\sum_{a_i} q_i(a_i \mid o_i)\,\bar{U}_i(o_i, a_i)$ with $\bar{U}_i(o_i, a_i) = \E_{h \mid o_i}[U_i(h, a_i)]$. Thus
\[
  \mathcal{F}(q) = \E_\mu[c(h)] - \eta \sum_{i=1}^n \E_{o_i}\!\left[\sum_{a_i} q_i(a_i \mid o_i)\log\frac{q_i(a_i \mid o_i)}{\rho_i(a_i \mid o_i)\,e^{\bar{U}_i(o_i, a_i)/\eta}}\right].
\]
Letting $q_i^0(a_i \mid o_i) \propto \rho_i(a_i \mid o_i)\,e^{\bar{U}_i(o_i, a_i)/\eta}$ denote the $\alpha \to 0$ projection, substituting $\rho_i e^{\bar{U}_i/\eta} = Z_i^0(o_i)\,q_i^0$ yields the exact identity
\[
  \mathcal{F}(q^0) - \mathcal{F}(q) = \eta \sum_{i=1}^n \E_\mu\,\KL\!\big(q_i(\cdot \mid o_i) \,\big\|\, q_i^0(\cdot \mid o_i)\big) \ge 0.
\]
Hence $q^0$ ($\alpha \to 0$) is the unique \emph{global} maximizer over all product policies whenever $A$ is additive. By the same linearity, if only a single agent $i$ updates while teammates remain fixed at $\rho_{-i}$, then $\E_{\mu,\, q_i\rho_{-i}}[A]$ is linear in $q_i$, so inside any KL ball $\E_\mu\,\KL(q_i \,\|\, \rho_i) \le \kappa$, the $\alpha \to 0$ exponential tilt maximizes one-step expected return. Any one-step improvement from $\alpha > 0$ necessarily arises from \emph{multiple agents updating concurrently} across an interaction term.

\subsection{Two-Stage Teammate Projection and Pairwise \texorpdfstring{$O(n|\mathcal{A}|^2)$}{O(n|A|\textasciicircum 2)} Factorization}
\label{app:prop2}

\subsubsection{Two-Stage Projection and Hidden-State Variance Gap}
\label{app:twostage}

\begin{proposition}[Two-Stage Projection Separating Teammates from Environment Randomness]
\label{prop:two-stage}
Define stage~1 by projecting $p(\cdot \mid h)$ at order $\alpha > 0$ onto an intermediate state-conditioned policy $\tilde{q}_i(\cdot \mid h)$ holding teammates at $\rho_{-i}(\cdot \mid h)$, and define stage~2 by projecting $\tilde{q}_i$ onto $q_i(\cdot \mid o_i)$ via reverse KL ($\alpha \to 0$) over $h \sim \mu(\cdot \mid o_i)$. Then the resulting policy satisfies Equation~\eqref{eq:two-stage}:
\[
  q_i(a_i \mid o_i) \propto \rho_i(a_i \mid o_i)\,\exp\!\Big(\E_{h \sim \mu(\cdot \mid o_i)}\!\big[M_\alpha^{\rho_{-i}(\cdot \mid h)}[X(h, a_i, a_{-i})]\big]\Big).
\]
Furthermore, letting $Y_\alpha(h, a_i) \triangleq M_\alpha^{\rho_{-i}(\cdot \mid h)}[X(h, a_i, a_{-i})]$, the single-stage score in Equation~\eqref{eq:closed-form} exceeds the two-stage score by an environment-variance bonus:
\[
  M_\alpha^{\nu_i}[X] - \E_{h \mid o_i}\!\big[Y_\alpha(h, a_i)\big] = \frac{\alpha}{2}\,\Var_{h \mid o_i}\!\big(Y_\alpha(h, a_i)\big) + O(\alpha^2).
\]
\end{proposition}
\begin{proof}
\begin{enumerate}
  \item Applying Theorem~\ref{thm:local-proj} (Equation~\eqref{eq:closed-form}) in stage~1 to $\tilde{q}_i(\cdot \mid h)$ (where $h$ is observed and only $a_{-i} \sim \rho_{-i}(\cdot \mid h)$ is unobserved) gives
  \[
    \log \tilde{q}_i(a_i \mid h) = \log\rho_i(a_i \mid o_i) + Y_\alpha(h, a_i) - \log \tilde{Z}_i(h),
  \]
  where $Y_\alpha(h, a_i) = M_\alpha^{\rho_{-i}(\cdot \mid h)}[X(h, a_i, a_{-i})]$.
  \item In stage~2, minimizing $\E_{h \sim \mu(\cdot \mid o_i)}[\KL(q_i(\cdot \mid o_i) \,\|\, \tilde{q}_i(\cdot \mid h))]$ expands to minimizing $\sum_{a_i} q_i(a_i \mid o_i)\big[\log q_i(a_i \mid o_i) - \E_{h \mid o_i}[\log \tilde{q}_i(a_i \mid h)]\big]$.
  \item By Lemma~\ref{lem:template-a}, $\log q_i(a_i \mid o_i) = \E_{h \mid o_i}[\log\tilde{q}_i(a_i \mid h)] + \mathrm{const}(o_i)$. Because $-\E_{h \mid o_i}[\log\tilde{Z}_i(h)]$ does not depend on $a_i$, it merges into $\mathrm{const}(o_i)$, giving Equation~\eqref{eq:two-stage}.
  \item By the tower property and small-$\alpha$ variance expansion of $M_\alpha$ (Appendix~\ref{app:tk-emean}),
  \[
    M_\alpha^{\nu_i}[X] = M_\alpha^{h \mid o_i}\!\big[Y_\alpha(h, a_i)\big] = \E_{h \mid o_i}\!\big[Y_\alpha(h, a_i)\big] + \frac{\alpha}{2}\Var_{h \mid o_i}\!\big(Y_\alpha(h, a_i)\big) + O(\alpha^2).
  \]
  Thus Equations~\eqref{eq:closed-form} and~\eqref{eq:two-stage} coincide if and only if $Y_\alpha(h, a_i) - Y_\alpha(h', a_i)$ is constant in $a_i$ across histories $h, h'$ sharing $o_i$.
\end{enumerate}
\end{proof}

\subsubsection{Exact \texorpdfstring{$O(n|\mathcal{A}|^2)$}{O(n|A|\textasciicircum 2)} Factorization for Star-Shaped Pairwise Critics}
\label{app:pairwise}

Directly evaluating $M_\beta^{\rho_{-i}}[Q(h, a_i, a_{-i})]$ sums over $|\mathcal{A}|^{n-1}$ joint teammate actions. Suppose instead that agent $i$'s critic admits a pairwise interaction form $Q_i(h, a) = V(h) + u_i(h, a_i) + \sum_{j \neq i} M_{ij}(h, a_i, a_j)$. Because teammates act independently under $\rho_{-i}(a_{-i} \mid h) = \prod_{j \neq i} \rho_j(a_j \mid o_j)$, the exponential moment factors exactly:
\begin{align*}
  \E_{\rho_{-i}}\!\big[e^{\beta Q_i(h, a_i, a_{-i})}\big]
    &= e^{\beta(V(h) + u_i(h, a_i))} \sum_{a_{-i}} \prod_{j \neq i} \Big[\rho_j(a_j \mid o_j)\,e^{\beta M_{ij}(h, a_i, a_j)}\Big] \\
    &= e^{\beta(V(h) + u_i(h, a_i))} \prod_{j \neq i}\left(\sum_{a_j \in \mathcal{A}_j} \rho_j(a_j \mid o_j)\,e^{\beta M_{ij}(h, a_i, a_j)}\right).
\end{align*}
Taking $\frac{1}{\beta}\log(\cdot)$ converts the product over $j \neq i$ into a sum:
\[
  M_\beta^{\rho_{-i}}\!\big[Q_i(h, a_i, a_{-i})\big] = V(h) + u_i(h, a_i) + \sum_{j \neq i} \frac{1}{\beta}\log\!\left(\sum_{a_j \in \mathcal{A}_j} \rho_j(a_j \mid o_j)\,e^{\beta M_{ij}(h, a_i, a_j)}\right).
\]
Evaluating this score for all $|\mathcal{A}_i|$ actions of agent $i$ requires $(n - 1)|\mathcal{A}_i||\mathcal{A}| = O(n|\mathcal{A}|^2)$ operations rather than $|\mathcal{A}|^n$.

\subsection{Team-Size Coordination Boundary and Positive-Part Advantage Clipping}
\label{app:thm2}

\begin{theorem}[$n$-Agent Coordination Boundary: Exponential Mean vs.\ Advantage Clipping]
\label{thm:scaling}
Consider the single-state $n$-agent Stag Hunt ($n \ge 2$, actions $\{S, H\}$) with unanimous payoffs $R_S > R_H > 0$ and split payoff $0$, initialized symmetrically at $\rho_k(S) = x \in (0, \tfrac{1}{2})$ and $\rho_k(H) = y = 1 - x$.
\begin{enumerate}
  \item Under simultaneous updates of Equation~\eqref{eq:closed-form} with $\beta = \alpha/\eta > 0$, $q_i^\star(S) > x$ and iterates converge monotonically to unanimous Stag ($x_t \to 1$) if and only if
  \[
    \frac{e^{\beta R_S} - 1}{e^{\beta R_H} - 1} > \left(\frac{1 - x}{x}\right)^{\!n-1},
  \]
  whose critical threshold grows linearly in $n$:
  \[
    \beta^\star(n) = \frac{n - 1}{R_S - R_H}\log\!\left(\frac{1 - x}{x}\right) + O\!\big(e^{-\beta^\star R_H}\big).
  \]
  \item Under $\alpha \to 0$ with positive-part clipped advantage $A_+(a) = \max(R(a) - \bar{R}, 0)$ \citep{optimappo}, where $\bar{R} = x^n R_S + y^n R_H$, favoring Stag requires the payoff ratio $r = R_S / R_H$ to exceed
  \[
    c_{\mathrm{clip}}(n) = \frac{K - (K - 1)y^n}{1 + (K - 1)x^n} \sim K = \left(\frac{1 - x}{x}\right)^{\!n-1},
  \]
  which grows exponentially in $n$.
\end{enumerate}
\end{theorem}

\begin{proof}
\textbf{Part 1: Exponential-mean boundary and linear scaling.}
\begin{enumerate}
  \item When agent $i$ plays $S$, payoff $R(S, a_{-i})$ equals $R_S$ if all $n - 1$ teammates play $S$ (probability $x^{n-1}$) and $0$ otherwise (probability $1 - x^{n-1}$). Using $e^{\beta \cdot 0} = 1$,
  \[
    \E_{\rho_{-i}}\!\big[e^{\beta R(S, a_{-i})}\big] = x^{n-1} e^{\beta R_S} + (1 - x^{n-1}) = 1 + x^{n-1}\big(e^{\beta R_S} - 1\big).
  \]
  \item Identically, when agent $i$ plays $H$, payoff $R_H$ occurs with probability $y^{n-1} = (1 - x)^{n-1}$:
  \[
    \E_{\rho_{-i}}\!\big[e^{\beta R(H, a_{-i})}\big] = 1 + (1 - x)^{n-1}\big(e^{\beta R_H} - 1\big).
  \]
  \item Taking log-odds of Equation~\eqref{eq:closed-form} (where $-\log Z$ cancels in the difference) gives
  \[
    \log\frac{q_i^\star(S)}{q_i^\star(H)} - \log\frac{x}{1 - x} = \frac{1}{\alpha}\log\frac{1 + x^{n-1}(e^{\beta R_S} - 1)}{1 + (1 - x)^{n-1}(e^{\beta R_H} - 1)}.
  \]
  Hence $q_i^\star(S) > x$ if and only if $1 + x^{n-1}(e^{\beta R_S} - 1) > 1 + (1 - x)^{n-1}(e^{\beta R_H} - 1)$, which rearranges to
  \[
    \frac{e^{\beta R_S} - 1}{e^{\beta R_H} - 1} > \left(\frac{1 - x}{x}\right)^{\!n-1}.
  \]
  \item \emph{Global convergence.} As $x$ increases, $((1 - x)/x)^{n-1}$ strictly decreases. Therefore, if the inequality holds at $x_0$, then $x_1 > x_0$ satisfies the inequality by a strictly wider margin at every subsequent iteration, driving $x_t \to 1$.
  \item \emph{Asymptotics.} Taking logarithms at equality $\beta = \beta^\star$ yields
  \[
    \beta^\star(R_S - R_H) + \log\frac{1 - e^{-\beta^\star R_S}}{1 - e^{-\beta^\star R_H}} = (n - 1)\log\!\left(\frac{1 - x}{x}\right).
  \]
  Since $\log(1 - e^{-\beta^\star R}) = O(e^{-\beta^\star R})$ and $R_S > R_H$, dividing by $R_S - R_H$ yields Equation~\eqref{eq:scaling-law}.
\end{enumerate}

\medskip\noindent\textbf{Part 2: Positive-part advantage clipping.}
\begin{enumerate}
  \item Because every split earns $0 < \bar{R}$, clipping zeroes out all split outcomes: $A_+(\text{split}) = 0$.
  \item Taking ordinary expectation over teammates gives $\E_{\rho_{-i}}[A_+(S, a_{-i})] = x^{n-1}[R_S - \bar{R}]_+$ and $\E_{\rho_{-i}}[A_+(H, a_{-i})] = y^{n-1}[R_H - \bar{R}]_+$.
  \item Set $r = R_S / R_H > 1$ and $K = (y/x)^{n-1}$, so $\bar{R}/R_H = y^n + x^n r$. At the critical threshold $r = c_{\mathrm{clip}}(n)$, $1 > y^n + x^n r$ so both positive parts are active; favoring $S$ over $H$ requires
  \[
    x^{n-1}\big(r - y^n - x^n r\big) > y^{n-1}\big(1 - y^n - x^n r\big).
  \]
  \item Dividing by $x^{n-1}$ and collecting terms in $r$ gives $r(1 - x^n + K x^n) > K(1 - y^n) + y^n$, which solves to
  \[
    r > c_{\mathrm{clip}}(n) = \frac{K - (K - 1)y^n}{1 + (K - 1)x^n}.
  \]
  For $x < \tfrac{1}{2}$, $K x^n = x y^{n-1} \to 0$ and $y^n \to 0$ exponentially fast, so $c_{\mathrm{clip}}(n) \sim K = ((1 - x)/x)^{n-1}$.
\end{enumerate}
\end{proof}

\begin{remark}[Numerical values for $n \in \{2, 3, 4, 5\}$ at $x = 0.10$, $R_S = 4$, $R_H = 1$]
Here $(1 - x)/x = 9$, so $K = 9^{n-1} \in \{9, 81, 729, 6561\}$. Writing $u = e^\beta$ gives $\frac{e^{4\beta} - 1}{e^\beta - 1} = u^3 + u^2 + u + 1$. Solving $u^3 + u^2 + u + 1 = 9^{n-1}$ yields $\beta^\star(2) = 0.45630$, $\beta^\star(3) = 1.36830$, $\beta^\star(4) = 2.15628$, and $\beta^\star(5) = 2.91098$ (Figure~\ref{fig:scaling}a). Under positive-part clipping, $c_{\mathrm{clip}}(2) = 2.3333$ (escaping since $4 > 2.333$), $c_{\mathrm{clip}}(3) = 21.0000$ (trapped since $4 < 21$), $c_{\mathrm{clip}}(4) = 234.3020$, and $c_{\mathrm{clip}}(5) = 2521.9459$ (Figure~\ref{fig:scaling}b).
\end{remark}

\subsection{Second-Order Schedule Gain and Continuous-Action Gaussian Curvature}
\label{app:schedule}

\begin{proposition}[Second-Order Separation Between Sequential and Simultaneous Updates]
\label{prop:schedule}
Let $\lambda = 1/\eta \to 0$ for fixed finite $\alpha \ge 0$, with centered joint advantage $\E_{\rho(\cdot \mid h)}[A(h, a)] = 0$ and local expected advantages $g_i(o_i, a_i) = \E_{\nu_i}[A(h, a_i, a_{-i})]$. Comparing one simultaneous round $q^{\mathrm{sim}} = \prod_{i=1}^n q_i^{\mathrm{sim}}$ against one sequential round $q^{\mathrm{seq}} = \prod_{i=1}^n q_i^{\mathrm{seq}}$ in order $(1, \dots, n)$ gives Equation~\eqref{eq:schedule-gap}:
\[
  \E_{\mu,\, q^{\mathrm{seq}}}[A] - \E_{\mu,\, q^{\mathrm{sim}}}[A] = (1 - \alpha)\,\lambda^2 \sum_{i < j} C_{ij} + O(\lambda^3), \qquad C_{ij} = \E_{\mu\rho}\!\big[A(h, a)\,g_i(o_i, a_i)\,g_j(o_j, a_j)\big].
\]
\end{proposition}
\begin{proof}
Note that $\E_{\rho_i(\cdot \mid o_i)}[g_i(o_i, a_i)] = \E_{\mu\rho}[A \mid o_i] = 0$.
\begin{enumerate}
  \item Under simultaneous updates ($r_{-i} = \rho_{-i}$), $M_\alpha^{\nu_i}[X] = \lambda g_i + O(\lambda^2)$ up to $a_i$-free terms (Appendix~\ref{app:sim}), so normalizing yields
  \[
    q_i^{\mathrm{sim}}(a_i \mid o_i) = \rho_i(a_i \mid o_i)\Big[1 + \lambda\,g_i(o_i, a_i) + O(\lambda^2)\Big].
  \]
  \item Along the sequential order $(1, \dots, n)$, each predecessor $j < i$ agrees with $q_j^{\mathrm{sim}}$ at $O(\lambda)$, so by $(1 + u)^{1-\alpha} = 1 + (1 - \alpha)u + O(u^2)$,
  \[
    \left(\frac{q_j^{\mathrm{seq}}(a_j \mid o_j)}{\rho_j(a_j \mid o_j)}\right)^{\!1-\alpha} = 1 + (1 - \alpha)\lambda\,g_j(o_j, a_j) + O(\lambda^2).
  \]
  \item Inside Equation~\eqref{eq:general-ref} for agent $i$, note that $Z(h) = \E_{\rho(\cdot \mid h)}[e^{\lambda A}] = 1 + O(\lambda^2)$ (since $\E_{\rho(\cdot \mid h)}[A] = 0$), so $\log Z(h) = O(\lambda^2)$ and $e^{\alpha X} = 1 + \alpha\lambda A + O(\lambda^2)$. Expanding against $\prod_{j < i}\big(1 + (1 - \alpha)\lambda g_j + O(\lambda^2)\big)$ inside $\frac{1}{\alpha}\log\E_{\nu_i}[\cdot]$, the cross term between $\alpha\lambda A$ and $(1 - \alpha)\lambda g_j$ divides by $\alpha$ to produce
  \[
    \frac{1}{\alpha}\log\E_{\nu_i}\!\left[e^{\alpha X}\prod_{j < i}\left(\frac{q_j^{\mathrm{seq}}}{\rho_j}\right)^{\!1-\alpha}\right] = M_\alpha^{\nu_i}[X] + (1 - \alpha)\lambda^2 \sum_{j < i} \E_{\nu_i}[A\,g_j] + \mathrm{const}(o_i) + O(\lambda^3).
  \]
  \item Subtracting $q_i^{\mathrm{sim}}$ from $q_i^{\mathrm{seq}}$ cancels the $O(1)$ and $O(\lambda)$ terms identically, leaving
  \begin{align*}
    \Delta q_i(a_i \mid o_i) &\triangleq q_i^{\mathrm{seq}}(a_i \mid o_i) - q_i^{\mathrm{sim}}(a_i \mid o_i) \\
      &= \rho_i(a_i \mid o_i)\,(1 - \alpha)\lambda^2 \sum_{j < i}\Big(\E_{\nu_i}[A\,g_j] - \E_{\mu\rho}[A\,g_j \mid o_i]\Big) + O(\lambda^3).
  \end{align*}
  \item Because $\Delta q_i = O(\lambda^2)$ whereas $q_k - \rho_k = O(\lambda)$, replacing $q_k$ by $\rho_k$ beside $\Delta q_i$ incurs only $O(\lambda^3)$ error:
  \[
    \prod_{i=1}^n q_i^{\mathrm{seq}} - \prod_{i=1}^n q_i^{\mathrm{sim}} = \sum_{i=1}^n \Delta q_i \prod_{k \neq i} \rho_k + O(\lambda^3).
  \]
  \item Integrating against $A(h, a)$ and averaging over $(h, a_{-i}) \sim \nu_i$ inside the $i$-th term yields
  \[
    \E_{\mu,\, q^{\mathrm{seq}}}[A] - \E_{\mu,\, q^{\mathrm{sim}}}[A] = \sum_{i=1}^n \E_{\mu\rho}\!\left[\frac{\Delta q_i(a_i \mid o_i)}{\rho_i(a_i \mid o_i)}\,g_i(o_i, a_i)\right] + O(\lambda^3).
  \]
  \item Substituting Step~4 (where the $a_i$-free term $\E_{\mu\rho}[A\,g_j \mid o_i]$ drops out since $\E_{\rho_i}[g_i] = 0$) and pulling $g_i(o_i, a_i)$ inside $\E_{\nu_i}$ via the tower rule gives
  \[
    \E_{\mu,\, q^{\mathrm{seq}}}[A] - \E_{\mu,\, q^{\mathrm{sim}}}[A] = (1 - \alpha)\lambda^2 \sum_{i=1}^n \sum_{j < i} \E_{\mu\rho}\!\big[A(h, a)\,g_i(o_i, a_i)\,g_j(o_j, a_j)\big] + O(\lambda^3),
  \]
  which equals $(1 - \alpha)\lambda^2 \sum_{i < j} C_{ij} + O(\lambda^3)$ by symmetry of $C_{ij} = C_{ji}$. (In a $\gamma$-discounted MDP with $(1-\gamma)$-normalized occupancy $\mu$, the performance-difference lemma scales this gain by $\frac{1}{1-\gamma}$.)
\end{enumerate}
\end{proof}

\begin{remark}[Numerical check of $C_{12}$ on the $2 \times 2$ Stag Hunt]
At $\rho_1(S) = \rho_2(S) = 0.10$ ($V^\rho = 0.85$), the centered advantage is $A(S,S) = +3.15$, $A(S,H) = A(H,S) = -0.85$, and $A(H,H) = +0.15$. Local expected advantages are $g_i(S) = 0.40 - 0.85 = -0.45$ and $g_i(H) = 0.90 - 0.85 = +0.05$. Summing $\rho(a_1, a_2)\,A(a_1, a_2)\,g_1(a_1)\,g_2(a_2)$ across all four cells gives $0.01(3.15)(-0.45)^2 + 2\cdot 0.09(-0.85)(-0.45)(0.05) + 0.81(0.15)(0.05)^2 = 0.00637875 + 0.00344250 + 0.00030375 = 0.010125$.
\end{remark}

\begin{corollary}[Continuous-Action Gaussian Curvature Shift]
\label{cor:gaussian}
Let continuous actions $u = (u_i, u_{-i})$ satisfy $u_{-i} \sim \mathcal{N}(0, \Sigma)$ under a quadratic joint advantage
\[
  A(u_i, u_{-i}) = g_i^\top u_i + g_{-i}^\top u_{-i} + \tfrac{1}{2}u_i^\top H_{ii} u_i + u_i^\top H_{i,-i} u_{-i} + \tfrac{1}{2}u_{-i}^\top C u_{-i}.
\]
Whenever $\Sigma^{-1} - \beta C \succ 0$, setting $S_\beta = (\Sigma^{-1} - \beta C)^{-1}$ and $H_{-i,i} = H_{i,-i}^\top$ yields the exact quadratic local score
\[
  M_\beta^{\rho_{-i}}\!\big[A(u_i, u_{-i})\big] = \big(g_i + \beta H_{i,-i} S_\beta g_{-i}\big)^\top u_i + \tfrac{1}{2}\,u_i^\top\big(H_{ii} + \beta H_{i,-i} S_\beta H_{-i,i}\big)u_i + \mathrm{const}.
\]
\end{corollary}
\begin{proof}
Evaluating $\frac{1}{\beta}\log \int (2\pi)^{-k/2}|\Sigma|^{-1/2}\exp\big(\beta A(u_i, u_{-i}) - \tfrac{1}{2}u_{-i}^\top \Sigma^{-1} u_{-i}\big)\,du_{-i}$ by completing the square in $u_{-i}$ with linear coefficient $b(u_i) = \beta(g_{-i} + H_{-i,i} u_i)$ and precision matrix $S_\beta^{-1} = \Sigma^{-1} - \beta C \succ 0$ produces $\frac{1}{2\beta}b(u_i)^\top S_\beta b(u_i)$ up to $u_i$-independent log-determinant constants. Expanding $\frac{\beta}{2}(g_{-i} + H_{-i,i} u_i)^\top S_\beta (g_{-i} + H_{-i,i} u_i)$ and adding $g_i^\top u_i + \frac{1}{2}u_i^\top H_{ii} u_i$ yields the stated quadratic form.
\end{proof}
Observe that optimism $\beta$ alters agent $i$'s local target solely through the cross-curvature $H_{i,-i}$ (vanishing whenever $H_{i,-i} = 0$), and at $\beta = 1/\eta$ ($\alpha = 1$), subtracting $\frac{1}{2\eta}u_i^\top \Sigma_i^{-1} u_i$ reproduces the exact Schur-complement precision of the joint Gaussian target's marginal.

\end{document}